\documentclass{article}

\usepackage{microtype}
\usepackage{graphicx}
\usepackage{subcaption}
\usepackage{booktabs} % for professional tables

\usepackage{hyperref}
\let\ICMLorigaddcontentsline\addcontentsline

\usepackage[preprint]{icml2027}

\usepackage{amsmath}
\usepackage{amssymb}
\usepackage{mathtools}
\usepackage{amsthm}

\usepackage[capitalize,noabbrev]{cleveref}

\usepackage{booktabs, multirow, longtable}
\usepackage{amsthm,amsmath,amssymb,amsfonts,amscd}
\usepackage{enumitem}
\setlist[itemize]{nosep, leftmargin=*}
\setlist[enumerate]{nosep, leftmargin=*}

\renewcommand{\arraystretch}{0.95}

\newif\ifshowcomments
\showcommentstrue     % show comments
\theoremstyle{plain}

\theoremstyle{definition}

\theoremstyle{remark}

\usepackage[textsize=tiny]{todonotes}

\icmltitlerunning{FlowFloor: Flow Matching with Informed Initial Distribution and Curriculum Learning for VLSI Floorplanning}

\begin{document}

\twocolumn[
  \icmltitle{FlowFloor: Flow Matching with Informed Initial Distribution \\ and Curriculum Learning for VLSI Floorplanning}

  % the [accepted] option to the icml2027 package.


  \icmlsetsymbol{equal}{*}

  \begin{icmlauthorlist}
    \icmlauthor{Miquel Alberti-Binimelis}{bsc,upc}
    \icmlauthor{Pablo Agustin Martin-Torres}{bsc,upc}
    \icmlauthor{Yilihamujiang Yimamu}{upc}
    \icmlauthor{Emanuele Parisi}{bsc}
    \icmlauthor{Jose Fernando Nuñez}{bsc,upc}
    \icmlauthor{Blanca Llauradó}{bsc,upc}
    \icmlauthor{Axel Martin Romero Antolin}{bsc,upc}
    \icmlauthor{Roger Figueras Bagué}{bsc}
    \icmlauthor{Jezabel Curbelo}{upc}
    \icmlauthor{Miquel Moreto}{bsc,upc}
    \icmlauthor{Dario Garcia-Gasulla}{bsc}
    \icmlauthor{Francesc Moll}{bsc,upc}
    \icmlauthor{Jordi Cortadella}{upc}
    \icmlauthor{Gokcen Kestor}{bsc}

  \end{icmlauthorlist}

  \icmlaffiliation{bsc}{Barcelona Supercomputing Center (BSC)}
  \icmlaffiliation{upc}{Universitat Politècnica de Catalunya - BarcelonaTech (UPC)}

  \icmlcorrespondingauthor{Miquel Alberti-Binimelis}{miquel.alberti@bsc.es}

  \icmlkeywords{Machine Learning, Floorplanning, Flow Matching}

  \vskip 0.3in
]



\printAffiliationsAndNotice{}  % no special notice (required even if empty)

\begin{abstract}

We introduce FlowFloor, a flow matching framework for constrained VLSI floorplanning that jointly generates block positions and shapes. By constructing an instance-informed source distribution that directly encodes design constraints and connectivity, FlowFloor learns straighter transport trajectories and requires fewer integration steps than uninformative priors. Crucially, since this straightness persists during training, single-step estimates of the final layout remain reliable, enabling a staged curriculum that directly optimizes differentiable physical-design objectives. Ablations confirm that this informed prior substantially outperforms Gaussian and uniform baselines. Pairing the rapid candidate generation of flow models with the accuracy of an optimization-based legalizer, FlowFloor closely matches Intel's reference solutions on FloorSet-Lite, with average increases of only $0.81\%$ in total HPWL and $0.08\%$ in area while eliminating all hard constraint violations. Finally, we introduce a topological diversity metric to quantify structural variation and diversity retention across generated candidate pools spanning HPWL–area Pareto fronts. Code\footnote{https://github.com/HPAI-CS-BSC/FlowFloor} and model weights\footnote{https://huggingface.co/HPAI-CS-BSC/FlowFloor} are publicly available.

\end{abstract}

\section{Introduction}

Floorplanning is a critical step in chip design aiming to determine the positions and shapes of major system-on-chip blocks, strongly influencing downstream placement, routing, wirelength, area, timing, power, and design closure. It is challenging because competing geometric objectives must be optimized under non-overlap, shape, preplacement, boundary, multi-instantiation, and clustering constraints~\cite{adya_markov_fixed_outline2003,huang2023handling}.

Classical floorplanning relies on stochastic search over topological representations, multilevel decomposition, or analytical optimization followed by legalization~\cite{chang2000b,lee2003multilevel,yan2010defer,zhan_fixed-floorplanning_2006,li_global_2023,luo_large-scale_2008}. Although effective, these methods solve each design independently and can be sensitive to initialization and objective formulation. As circuit scale grows, repeated instance-specific optimization becomes increasingly costly, motivating learning-based methods that reuse design priors across circuits. However, most existing approaches target fixed-shape macro placement, where large predesigned blocks, such as memories and IP cores, are positioned without changing their dimensions. Sequential reinforcement-learning macro placers require costly circuit-specific adaptation with interdependent decisions
~\cite{LaiNIPS22,YaoICML23}. Recent generative
methods instead update all macro coordinates jointly via guided diffusion~\cite{trung2026diffplaceconditionaldiffusionframework,lee2025chip}, or flow matching with greedy legalization
~\cite{xie2026flowplaceflowmatchingchip}. 
In contrast, floorplanning requires jointly determining block shapes and satisfying heterogeneous constraints. Although~\cite{het_Graph_Network_Floorplanning} train a diffusion model on FloorSet~\cite{mallappa2024floorsetvlsifloorplanning}, it predicts only initial block positions, delegating shapes and optimization to an analytical solver~\cite{huang2023handling} while leaving cluster, MIB, and boundary constraints unaddressed. These limitations motivate a generative approach that explicitly exploits problem-specific geometric and connectivity information while jointly optimizing block positions and shapes under competing design objectives.

To this end, we introduce \textbf{FlowFloor}, an objective-aware flow-matching framework for joint position-and-shape generation in constrained very-large-scale integration (VLSI) floorplanning, trained on Intel's FloorSet-Lite dataset~\cite{mallappa2024floorsetvlsifloorplanning}. We formulate generation as a continuous-time transport problem, learning a vector field that maps a structured, instance-dependent source distribution to high-quality layouts. Rather than starting from an uninformative Gaussian prior, we construct a structured initial distribution that directly encodes geometric constraints and connectivity, yielding straighter trajectories, faster sampling, and higher-quality floorplans. This straightness keeps single-step layout estimates accurate during training, enabling a staged curriculum that progressively adds wirelength, area, and overlap objectives alongside the flow-matching loss. At inference, efficient flow-based sampling generates a diverse pool of candidate floorplans, including ensembles of models trained across the curriculum. These candidates are then refined by a legalizer, combining rapid generative exploration with optimization-based accuracy to produce feasible layouts spanning the wirelength–area Pareto front.

We evaluate FlowFloor on the FloorSet-Lite test partition, considering both raw and legalized solution quality and conducting controlled ablation studies to isolate the contributions of structured initialization, learned transport, and curriculum-based generation. We further analyze the impact of the structured source distribution and curriculum learning on trajectory straightness and sampling efficiency. On average, FlowFloor closely matches the near-optimal FloorSet reference,  with increases of only 0.81\% in total Half-Perimeter Wire Length (HPWL) and 0.08\% in area. Legalization eliminates all hard-constraint violations, with an overall candidate-level legalization success rate of 93.42\%. Moreover, we measure diversity preservation relative to our structured initial distribution using a topological diversity metric. Finally, we study cross-benchmark transfer to the academic benchmark GSRC~\cite{gsrc}, whose connectivity representations, utilization targets, and constraint formulations differ substantially from FloorSet.

Our main contributions are the following:

\begin{itemize}
    \item \textbf{Constraint-informed flow matching for VLSI floorplanning.}
    We introduce FlowFloor, a flow-matching framework that jointly generates block positions and shapes under heterogeneous design constraints. FlowFloor constructs an instance-dependent source distribution that incorporates geometric constraints and connectivity information directly into the generative initialization, yielding straighter transport trajectories, improved sampling efficiency, and higher-quality floorplans compared with conventional source distributions.

    \item \textbf{Efficient transport and objective-aware curriculum learning.} We leverage the straightness of the learned transport trajectories to do single-step floorplan estimations during training, enabling direct optimization of physical-design objectives. A staged training strategy progressively introduces HPWL, chip-area, overlap, and block-area losses to balance competing objectives.

    \item \textbf{Hybrid generation and optimization-based legalization.}
    We combine learned generative exploration with numerical optimization to refine candidate floorplans. Ablations isolate the contributions of structured initialization and learned transport, demonstrating how they drive downstream solution quality.
    
    \item \textbf{Comprehensive experimental evaluation.} We evaluate FlowFloor on FloorSet-Lite and GSRC, analyzing solution quality, trajectory straightness, sampling efficiency, candidate-budget trade-offs, topological diversity, and cross-benchmark transfer limitations.

\end{itemize}

\section{Related Work}\label{sec:related_work}

\textbf{Classical floorplanning.}
Classical floorplanning methods encode non-slicing layouts using sequence pairs,
O-trees, or B*-trees, typically explored through simulated
annealing~\cite{murata1995rectangle,guo1999tree,chang2000b}.
Fixed-outline and multilevel approaches improve scalability by
clustering modules and progressively refining a reduced
representation~\cite{adya_markov_fixed_outline2003,lee2003multilevel,chen_new_2008}.
Other methods use hypergraph partitioning, deferred decisions, or
quasi-Newton optimization to reduce search complexity
~\cite{adya2004unification,yan2010defer,ji_quasi-newton-based_2021}.
These approaches optimize each design independently and remain
sensitive to decisions made during decomposition and search.

\textbf{Analytical floorplanning.}
Analytical floorplanners relax module positions and dimensions into
continuous variables and optimize differentiable approximations of
wirelength, density, and geometric constraints. Representative methods
use force-directed or convex formulations
~\cite{luo_large-scale_2008,lin2011ufo}, semidefinite
relaxations~\cite{li_global_2023}, and electrostatic or
Poisson-equation models
~\cite{zhan_fixed-floorplanning_2006,lin2014f,lin2018fast,li_pef_2023}.
Recent work also optimizes module orientation and aspect ratio in
large-scale fixed-outline floorplanning~\cite{huang2023handling}.
Because global optimization may leave residual overlaps or discrete
violations, legalization based on constraint graphs or geometric
refinement is typically required~\cite{li_global_2023,li_pef_2023}.
These methods scale to large designs and can enforce detailed constraints through legalization, but they solve each instance independently, and their quality can depend on the initial layout and the formulation of optimization objectives.

\textbf{Learning-based macro placement and floorplanning.}
Learning-based approaches aim to reuse netlist and geometric priors
across designs. Reinforcement-learning macro placers formulate
placement as a sequential process, assigning one macro at a
time~\cite{Mirhoseini2021gpm,LaiNIPS22}. This may require costly
circuit-specific optimization and makes later actions dependent on
earlier placements. ChiPFormer reduces adaptation cost through offline pretraining and transfer, but retains autoregressive placement and few-shot adaptation for unseen circuits~\cite{YaoICML23}.

Recent generative approaches instead model all macro coordinates
jointly. ChipDiffusion trains a graph-conditioned diffusion model on
synthetic netlists and applies gradient-based guidance for HPWL and
overlap~\cite{lee2025chip}. A geometric diffusion approach predicts
pairwise wirelength relations instead of absolute coordinates to
exploit translation and rotation invariance
~\cite{geo_diff_model_macro_plac}. DiffPlace combines conditional
diffusion, vector-wise message passing, energy conditioning, and
gradient guidance for wirelength, overlap, and congestion
~\cite{trung2026diffplaceconditionaldiffusionframework}. FlowPlace
uses flow matching with greedy legalization to generate overlap-free
macro placements~\cite{xie2026flowplaceflowmatchingchip}.

While these methods address fixed-shape macro placement with a limited set of physical objectives, floorplanning is a distinct problem tackled earlier in the physical design pipeline. It requires simultaneously positioning and shaping large chip components under a heterogeneous set of constraints. The only existing work applying a continuous-time generative model to this problem~\cite{het_Graph_Network_Floorplanning} trains a diffusion model on the FloorSet-Lite dataset. However, the diffusion model's role is limited to determining initial block positions; it relies entirely on an analytical floorplanner~\cite{huang2023handling} to predict shapes and resolve overlaps, and leaves the heterogeneous design constraints of FloorSet (cluster, MIB and boundary) unaddressed. In contrast, our flow models jointly generate block positions and shapes while explicitly accounting for these constraints, relying on a legalizer solely for final refinement.

From a modeling perspective, this prior work trains standard flow or diffusion models using generic Gaussian or uniform priors, deferring objective and constraint enforcement to gradient-based guidance techniques during sampling. In contrast, we introduce an instance-dependent source distribution and a curriculum learning strategy, directly embedding the distinct objectives and constraints of the floorplanning problem into the learned transport.

\section{Background}

\subsection{Constrained VLSI Floorplanning} \label{sec:floorplanning_formulation}
% FloorSet-Lite formulation, inputs, outputs, objectives, constraints

Floorplanning determines the positions and dimensions of design blocks within a prescribed die while minimizing wirelength and layout area subject to physical-design constraints. We adopt the formulation introduced by FloorSet~\cite{mallappa2024floorsetvlsifloorplanning}, which includes industry-relevant constraints for VLSI design, and use its FloorSet-Lite partition, which contains large-scale instances composed of rectangular blocks with limited whitespace. Connectivity is represented as a graph of pairwise block connections. The
instances are constructed from valid die partitions to reproduce characteristics observed in industrial designs and provide near-optimal reference layouts by construction.

The input to each instance consists of a maximum die size, fixed
boundary-pin locations, block connectivity, and design constraints.
For block $i$, we represent its center and dimensions by
$(c_{x,i},c_{y,i},w_i,h_i)$. Because FloorSet-Lite uses weighted 2-pin nets, each net's bounding-box half-perimeter reduces to a weighted Manhattan distance:
\begin{equation}
    \operatorname{HPWL}
    =
    \sum_{(i,j)\in\mathcal{E}}
    a_{ij} \left(
    |c_{x,i}-c_{x,j}| + |c_{y,i}-c_{y,j}|
    \right),
\end{equation}
where $a_{ij}$ is the edge weight and $\mathcal{E}$ spans both block-to-block (b2b) and pin-to-block (p2b, using fixed pin coordinates) nets. For block $i$, its right and top boundaries are $c_{x,i}+w_i/2$ and $c_{y,i}+h_i/2$, respectively. Because the lower-left layout corner is fixed at $(0,0)$, the occupied width and height are
\begin{equation}
    W
    = \max_i \left(c_{x,i}+\frac{w_i}{2}\right),
    \qquad
    H
    = \max_i \left(c_{y,i}+\frac{h_i}{2}\right).
\end{equation}
The occupied area is
$A =
W \times H$.
This definition encourages compact packing toward the lower-left die corner.

A valid floorplan must avoid block overlaps and satisfy the minimum area budget assigned to each block. FloorSet-Lite additionally
includes the following constraints:
\begin{itemize}[noitemsep]
    \item \textbf{Fixed}: the block dimensions are prescribed.
    \item \textbf{Preplaced}: both position and dimensions are
    prescribed.
    \item \textbf{Multi-instantiation block (MIB)}: all blocks in a
    group must share the same dimensions.
    \item \textbf{Cluster}: the union of the blocks in a group must
    form a connected polygonal region.
    \item \textbf{Boundary}: a block must touch a prescribed die edge.
\end{itemize}

We rely on the feasibility criterion provided by Intel at the ICCAD competition~\cite{iccad2026_probc_floorset}, which specifies that hard constraints are block area budgets (within a 1\% margin), non-overlap, fixed shape, and preplaced constraints. On the other hand, the remaining constraints are not required to hold exactly (soft constraints), which are cluster, MIB, and boundary conditions. We define normalized continuous violation measures to track training progress and quantify the magnitude of constraint violations. Their detailed formulations are provided in Appendix \ref{app_B:metric_def}.

\subsection{Flow Matching} \label{sec:background_FM}

A flow model is defined by a time-dependent vector field $u_t: [0,1] \times \mathbb{R}^d \to \mathbb{R}^d$. The data generation process is formulated as an initial value problem:
\begin{equation}\label{eq:ode}
    \frac{d}{dt}X_t = u_t^\theta(X_t), \quad X_0 \sim p_{init},
\end{equation}
where a neural network parameterizes $u_t^\theta$. The objective is to learn the parameters $\theta$ such that the trajectories $X_t$ given by the Ordinary Differential Equation (ODE) effectively move from noise (an easy-to-sample distribution $p_{init}$) to the unknown data distribution $p_{data}$ at time $t=1$.

Flow Matching simplifies this training process by defining conditional probability paths that interpolate between $p_{init}$ and individual data points $z \in \mathbb{R}^d$. Through a marginalization trick \cite{lipman2024flowmatchingguidecode}, it can be shown that the global vector field can be learned by merely minimizing the mean-squared error against these tractable conditional fields. Inspired by Optimal Transport, a conditional flow map is defined as $\psi_t(x_0\vert{}z) = tz + (1-t)x_0$, which enforces straight-line, constant-velocity trajectories from the initial state $x_0$ to the target $z$. The target vector field is simply the time derivative of this map, $u_t(x\vert{}z) = \frac{d}{dt}\psi_t(x_0\vert{}z) = z - x_0$, which yields a simulation-free regression objective:
\begin{equation} \label{eq:cfm_loss}
\mathcal{L}_{CFM}(\theta) = \mathbb{E}_{\substack{t \sim \text{Unif} \\ x_0 \sim p_{init}, z \sim p_{data} \\ x=tz + (1-t)x_0}} \left[ \Vert{} u_t^\theta(x) - (z - x_0) \Vert{}^2 \right].
\end{equation}

During sampling, several guidance techniques can be applied to steer the generation process: classifier guidance~\cite{dhariwal2021diffusion}, classifier-free guidance~\cite{ho2021classifierfree}, autoguidance~\cite{karras2024guidingdiffusionmodelbad}, and gradient-based methods that directly steer the ODE trajectories using the gradients of a target objective function~\cite{lee2025chip,trung2026diffplaceconditionaldiffusionframework}. Refer to Appendix~\ref{app_B:background_flow_matching} for a pedagogical introduction to Flow Matching and these techniques.

Finally, although diffusion models and flow matching are closely related, we adopt flow matching because it permits flexible source distributions, allowing us to replace Gaussian noise with an input-informed initialization (Section~\ref{sec:choice_of_init_dist}).

%Diffusion models are closely related to Flow Matching models. Instead of parameterizing the vector field $u_t$ that transports mass following the ODE in Equation \ref{eq:ode}, diffusion models parameterize the score function $\nabla_x \log{p_t(X_t)}$ that helps reverse the forward SDE $dX_t = f_t(X_t)dt + g_t dW_t$ that defines the probability path $p_t(x)$. The generative process is then defined by the reverse-time SDE: $dX_t = f_t(X)dt - 1/2 g_t² \nabla_X\log p_t(X_t)dt + g_t dW_t$. While some previous work opts for Diffusion (see Related Work), we believe Flow Matching to be better suited for this task. In addition to faster convergence and sampling efficiency \cite{lipman2022flow}, and no limitation with respect to the choice of initial distribution, learning an invertible map allows for sample editing, which may be useful for downstream tasks.
\section{Methodology}

FlowFloor combines learned generative exploration with optimization-based legalization in a two-stage hybrid pipeline. In the first stage, a conditional flow-based generator performs global exploration by producing diverse candidate floorplans from a learned layout distribution. In the second stage, candidates serve as high-quality initializations for a deterministic legalizer, which attempts to correct residual overlaps and constraint violations. Although some candidates cannot be legalized and are discarded, successful outputs preserve the generated layout structure as much as possible. Figure~\ref{fig:simplified_model_diagram} provides an overview of the framework.

\subsection{Flow-Based Floorplan Generator}

The learned component of FlowFloor generates an $N \times 4$ matrix, where $N$ is the maximum number of blocks (120 for FloorSet-Lite). Each block is represented by a single token containing its center coordinates $(c_x,c_y)$, width $w$, and height $h$. Representing each block as a complete geometric unit produces rectangular geometry by construction and simplifies downstream metric computation. Moreover, no positional embeddings are used, and the neural network is permutation-equivariant over blocks.

\subsubsection{Architecture}
\begin{figure}[t]
\centering
\includegraphics[width=\columnwidth]{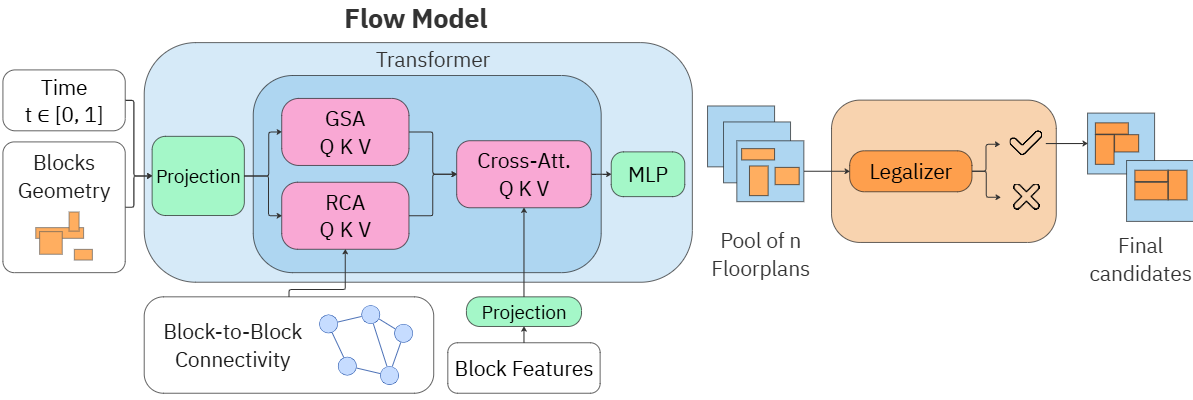}
\caption{Overview of the proposed hybrid floorplanning pipeline. The flow model combines global self-attention (GSA), connectivity-masked relational attention (RCA), and cross-attention over block features to generate a pool of candidates. These candidates are then passed through a legalizer to produce a set of high-quality floorplans.}
\label{fig:simplified_model_diagram}
\end{figure}

The architecture is largely based on the Diffusion Transformer (DiT)~\cite{Peebles_2023_ICCV}, as illustrated in Figure~\ref{fig:simplified_model_diagram}. The final network contains 97.6M parameters. To exploit the structure of floorplanning instances, we adapt the attention mechanisms used by HouseDiffusion~\cite{HouseDiffusion}. Global Self-Attention (GSA) models relationships across all blocks, while Relational Cross-Attention (RCA) encodes the graph topology through connectivity masking. Block features and design constraints are projected and incorporated through cross-attention. HouseDiffusion represents room boundaries as 1D polygonal loops of individual vertices and therefore uses Component-wise Self-Attention to model intra-room vertex relationships. In our formulation, each token already encapsulates the complete geometry of a rectangular block
$(c_x,c_y,w,h)$, making vertex-level attention unnecessary. We therefore omit Component-wise Self-Attention. Refer to Appendix~\ref{app_B:architecture_details} for architecture details and block features.

\subsubsection{Choice of Initial Distribution} \label{sec:choice_of_init_dist}
In standard continuous-time generative models, the initial distribution $p_{init}$ is conventionally defined as standard Gaussian noise. Consequently, the network must learn long, unconstrained trajectories to map pure noise to the highly structured data distribution $p_{data}$. However, Flow Matching allows for arbitrary choices of $p_{init}$, together with an arbitrary coupling of $(X_0, X_1) \sim (p_{init}, p_{data})$. As noted by \cite{lipman2024flowmatchingguidecode}, if the \textit{conditional} flow is the Optimal Transport path $\psi_t(x_0 \vert x_1) = t x_1 + (1-t) x_0$, then for any convex cost $c : \mathbb{R}^d \rightarrow \mathbb{R}_{\geq 0}$ with $\mathbb{E}[c(X_1 - X_0)] < \infty$, the \textit{marginal} transport cost is bounded above by the cost of the coupling:
\begin{equation} \label{eq:transport_cost_bound}
   \mathbb{E}[c(\psi_1(X_0) - X_0)] \leq \mathbb{E}[c(X_1 - X_0)], 
\end{equation}
where $\psi_1$ denotes here the time-$1$ map of the \emph{marginal} flow generated by $u_t(x) = \mathbb{E}[X_1 - X_0 \mid X_t = x]$. This implies that choosing an initial distribution \mbox{$X_0 \sim p_{init}$} that admits a low-cost coupling with the target $X_1 \sim p_{data}$ reduces the cost of the marginal transport maps.

%To this end, we encode crucial information from the input to create a random starting point as close to the target solution as possible. We do so by applying a hierarchical initialization strategy that prioritizes hard constraints. First, fixed and preplaced blocks are directly hard-coded, while flexible block dimensions are derived from their area budgets using log-uniformly sampled aspect ratios that are shared across MIB groups. Next, blocks with pin-to-block (p2b) connections are centered at their pin centroids to minimize connectivity costs, and boundary-constrained blocks are uniformly distributed along the target edges. To counterbalance this edge-heavy placement, the remaining free blocks are positioned using the mean of three independent uniform distributions, effectively concentrating their mass toward the empty die center. Finally, we enforce clustering conditions by shifting these free blocks toward cluster-specific anchor points with a slight jitter.

To this end, we encode instance-specific information to construct a stochastic initialization that is close to the target solution. We use a hierarchical strategy that prioritizes constraints. First, fixed and preplaced block quantities are set directly, while flexible
block dimensions are derived from their area budgets using
log-uniformly sampled aspect ratios shared across MIB groups. Next, blocks with pin-to-block (p2b) connections are initialized at their pin centroids to reduce connectivity cost, while boundary-constrained
blocks are distributed uniformly along their prescribed edges. To counterbalance this edge-heavy initialization, the remaining free blocks are positioned using the mean of three independent uniform samples, concentrating their probability mass toward the die center. Finally, cluster membership is encouraged by shifting blocks toward
cluster-specific anchor points with small random perturbations. For a more detailed explanation and a visualization of the resulting initial state, refer to Appendix~\ref{app_B:initial_dist_design} and Figure~\ref{fig:4_1_1_samp_12_quiver} (Appendix~\ref{app_A:media}).

Beyond the theoretical benefits suggested by Equation~\ref{eq:transport_cost_bound}, we empirically show that our instance-informed initialization improves training dynamics (Appendix~\ref{app_A:better_training_dynamics}),  sampling accuracy and speed (Section~\ref{sec:straightness}), and the final quality of the layouts (Section~\ref{sec:main_ablation_study}) compared with Gaussian and uniform flow model variants trained on the same budget. 

\subsubsection{Curriculum learning}

\begin{figure}[t]
\centering
\includegraphics[width=0.96\columnwidth]{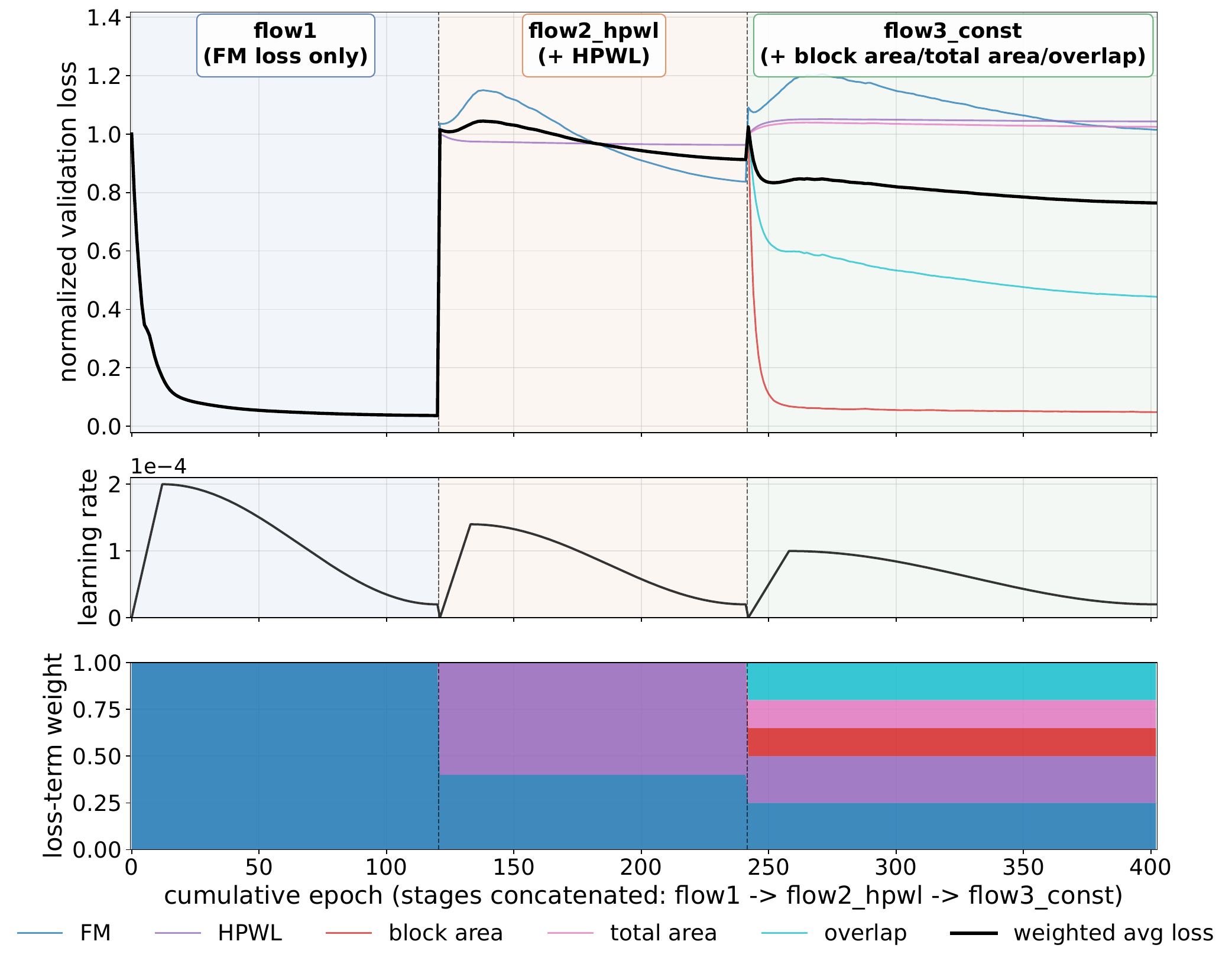}
\caption{
%Training loss curves across the three curriculum stages. As new loss terms are introduced, each subsequent stage reduces the peak learning rate to 70\% of the previous run to mitigate catastrophic forgetting (note the initial degradation of the Flow Matching loss at the start of each stage). To account for varying magnitude scales and enable precise relative weighting, all losses are normalized to an initial value of 1 at the beginning of each stage.
Training losses across the three curriculum stages. At each
transition, new objectives are introduced and the peak learning rate is
reduced to 70\% of the previous stage. Each loss is normalized to 1 at
the start of its stage.}
\label{fig:loss_curves}
\end{figure}

Floorplanning involves several competing objectives and constraints, so we adopt a staged curriculum: the model first learns the underlying transport field, and floorplanning-specific objectives are then introduced progressively. Figure~\ref{fig:loss_curves} shows the training losses for the three stages.

In the first stage, \texttt{flow1} is trained with $\mathcal{L}_{CFM}$ alone (Equation~\ref{eq:cfm_loss}), so that it learns from the straight-line interpolations between the initial and data distributions before any additional objective comes into play. The resulting trajectories are nearly straight: the straightness measures in Section~\ref{sec:straightness} and Appendix~\ref{App_A:curvature} show that the informed source distribution yields much straighter paths than an uninformed model. We exploit this to estimate the target in one step,
\begin{equation} \label{eq:one_step_estimate}
\hat{z} := x + (1-t)u_t^\theta(x),
\qquad x\sim p_t(\cdot\mid z).
\end{equation}
Differentiable floorplanning objectives can then be evaluated directly on $\hat{z}$ and incorporated into the training loss. Previous work~\cite{baldan2026physics} instead relies on a multi-step simulation to optimize on a reliable estimate of $z$, but our straight paths let us optimize on a single-step estimate.

Because HPWL is a primary floorplanning objective, the second stage introduces an auxiliary loss $\mathcal{L}_{HPWL}$ evaluated on
$\hat{z}$. Since $\mathcal{L}_{CFM}$ and
$\mathcal{L}_{HPWL}$ have different numerical scales, we estimate normalization constants from a representative subset of the training data and use them throughout training. The resulting loss is: 
$$
\mathcal{L}(\theta) = \alpha \tilde{\mathcal{L}}_{CFM}(\theta) + \beta \tilde{\mathcal{L}}_{HPWL}(\theta),
$$
where $\alpha=0.4$ and $\beta=0.6$ were selected empirically.
The resulting model is denoted by $\texttt{flow2\_hpwl}$. The final model \texttt{flow3\_const} was trained on the loss:
\begin{equation} \label{eq:multiobjective_loss}
    \begin{aligned}
        \mathcal{L}(\theta) &= 0.25 \tilde{\mathcal{L}}_{CFM}(\theta) + 0.25 \tilde{\mathcal{L}}_{HPWL}(\theta) \\
        &\quad + 0.15 \tilde{\mathcal{L}}_{B\_AREA}(\theta) + 0.15 \tilde{\mathcal{L}}_{G\_AREA}(\theta) \\
        &\quad + 0.2 \tilde{\mathcal{L}}_{OVLP}(\theta),
    \end{aligned}
\end{equation}
where we included loss terms that minimize the area of the chip ($\tilde{\mathcal{L}}_{G\_AREA}$), and the violations of overlap ($\tilde{\mathcal{L}}_{OVLP}$) and budget area ($\tilde{\mathcal{L}}_{B\_AREA}$). These loss terms are introduced jointly because they counterbalance one another: global-area minimization encourages compact packing toward the lower-left corner, while overlap and block-area penalties prevent excessive compression. Additional objectives can be added via analogous differentiable penalties.

% We retain $\tilde{\mathcal{L}}_{CFM}$ and $\tilde{\mathcal{L}}_{HPWL}$ to mitigate catastrophic forgetting. Maintaining an accurate flow-matching objective is important because the auxiliary losses are evaluated using one-step target predictions, which rely on the learned trajectories remaining approximately straight.

We retain $\tilde{\mathcal{L}}_{CFM}$ and $\tilde{\mathcal{L}}_{HPWL}$ to mitigate catastrophic forgetting. An accurate flow-matching objective is essential here, as the auxiliary losses rely on one-step target predictions that assume approximately straight trajectories. Although this strategy preserves core capabilities, \texttt{flow3\_const} still suffers a slight drop in HPWL quality. Therefore, we leverage both the \texttt{flow2\_hpwl} and \texttt{flow3\_const} models, yielding a diverse pool of candidate floorplans with complementary attributes.

\subsubsection{Sampling and Guidance} \label{sec:sampling_and_guidance}
During inference, we solve the ODE using a 50-step midpoint integrator. Because $\texttt{flow2\_hpwl}$ and $\texttt{flow3\_const}$ exhibit
complementary properties, we use both to construct the candidate pool. We also combine their predicted velocities using two inference-time strategies: $\texttt{ensemble\_avg}$ averages the two velocities, whereas $\texttt{ensemble\_greedy}$ selects, at each step, the velocity whose target $\hat{z}$ achieves the better score.
The score is defined by the time-dependent interpolation
$(1-t)\operatorname{HPWL} + t\operatorname{OVLP}$.

Scores like this can also be used to steer generation directly via gradient-based guidance, similar to~\cite{lee2025chip,trung2026diffplaceconditionaldiffusionframework}: instead of picking a velocity, we differentiate it at $\hat{z}$ and subtract the gradient from the model's velocity, $v \xleftarrow{} v - s \cdot \nabla f(\hat{z})$. We refer to this procedure as \textit{direct guidance}. It steers generation toward lower-penalty layouts without extra training or classifiers.

We conducted extensive ablations on direct guidance, classifier-free guidance, and autoguidance. Classifier-free guidance and autoguidance led to performance degradation (Appendices~\ref{app_A:CFG} and~\ref{app_A:AutoGuidance}, respectively), while direct guidance yielded improvements only on GSRC (Section~\ref{sec:transferability_GSRC}).

\subsection{Legalization}\label{sec:legalizer}

Because the flow model does not guarantee strict adherence to all design rules, we refine generated layouts using an optimization-based legalizer~\cite{yimamu2026chipfloorplanningcombiningconvex} extended to support FloorSet's constraints (MIB, cluster, and boundary). Legalization proceeds in three stages: (1) extracting and fixing, from the layout produced by the flow model, the relative ordering of blocks (e.g., ``block $a$ stays to the left of block $b$'') via Horizontal and Vertical Constraint Graphs~\cite{kahng2011vlsi}, which simplifies the optimization; (2) formulating an optimization problem over block centers $(c_x, c_y)$, dimensions $(w, h)$, die size $(W_{\text{die}}, H_{\text{die}})$, and slack variables $s_k \ge 0$; and (3) optimizing with IPOPT, warm-started from the flow-generated layout.

\paragraph{Objective Function.}
The optimization minimizes a smooth log-sum-exp approximation of half-perimeter wirelength ($\mathrm{WL}_{\mathrm{LSE}}$)~\cite{huang2023handling}, die half-perimeter, and constraint violations:
\begin{equation*}
\min_{\substack{c_x, c_y,\\ W_{\text{die}}, H_{\text{die}},\\ s}} 
\underbrace{\sum \mathrm{WL}_{\mathrm{LSE}}(c_x, c_y)}_{\text{wirelength}}
+ \underbrace{\gamma \, (W_{\text{die}} + H_{\text{die}})}_{\text{die size}}
+ \underbrace{\lambda \sum s_k}_{\text{violation}}
\end{equation*}
Soft-block widths and heights enter only through the constraints and are parameterized in the log domain ($W_i = \ln w_i$, $H_i = \ln h_i$) so that area budgets $w_i h_i = A_i$ become linear ($W_i + H_i = \ln A_i$). The price is that every constraint that is linear in $w_i$ (resp. $h_i$) now contains $e^{W_i}$ ($e^{H_i}$)~\cite{yimamu2026chipfloorplanningcombiningconvex}. Hard constraints (area budgets within 1\%, aspect-ratio limits and non-overlap) are enforced directly by the IPOPT solver.

\paragraph{FloorSet Constraints.}
We extend the formulation to FloorSet's additional soft constraints by relaxing them with non-negative slack variables $s_k$ penalized in the objective:
\begin{itemize}
    \item \textbf{MIB:} Blocks in the same MIB group $\mathcal{M}_k$ share identical dimensions: $W_i = W_j$ and $H_i = H_j$, $\forall i, j \in \mathcal{M}_k$.
    \item \textbf{Cluster:} A minimum spanning tree over each cluster defines horizontal ($\mathbf{E}_h$) and vertical ($\mathbf{E}_v$) adjacency pairs. Horizontal pairs $(L, R) \in \mathbf{E}_h$ must abut with overlapping $y$-intervals:
    \begin{align*}
        c_{x_R} - c_{x_L} &= \frac{1}{2}(e^{W_L} + e^{W_R}), \quad \forall (L,R) \in \mathbf{E}_h, \\
        |c_{y_L} - c_{y_R}| &\leq \frac{1}{2}(e^{H_L} + e^{H_R}), \quad \forall (L,R) \in \mathbf{E}_h,
    \end{align*}
    with symmetrical conditions for vertical pairs in $\mathbf{E}_v$.
    \item \textbf{Boundary:} Boundary blocks are anchored to their assigned die edges. For example, left-boundary blocks $\mathbf{V}_{\mathrm{L}}$ satisfy $c_{x_i} = \tfrac{1}{2}e^{W_i}$, $\forall i \in \mathbf{V}_{\mathrm{L}}$. Symmetrical rules apply to $\mathbf{V}_{\mathrm{R}}, \mathbf{V}_{\mathrm{B}}, \mathbf{V}_{\mathrm{T}}$ relative to $(W_{\text{die}}, H_{\text{die}})$.
\end{itemize}

Relaxing cluster and boundary equalities introduces concave terms, making the formulation non-convex. Thus, IPOPT yields locally optimal, warm-start-dependent solutions with possible convergence failures.

\subsection{Evaluation Metrics for Generative Diversity}

Because floorplanning entails a fundamental area--wirelength trade-off with no single optimal layout, generative diversity is a core quality metric overlooked by prior work. To ensure our pre-legalization metric translates into post-legalization diversity, we focus on what the legalizer leaves invariant (as discussed in the previous section): the Horizontal and Vertical Constraint Graphs ($G_H, G_V$), which also isolate topological variation from coordinate jitter.

Given $K$ generated candidate layouts $\mathcal{X} = \{\mathbf{x}_{1}, \dots, \mathbf{x}_{K}\}$ for an $N$-block instance, we construct $G_H$ and $G_V$ for each candidate $k$ from block pairs whose 1D vertical/horizontal bounding-box overlap exceeds a die-relative margin $\tau = 0.01 \cdot \max(W_{\text{die}}, H_{\text{die}})$, to ignore marginal contacts. Transitive reduction removes redundant indirect edges, yielding minimal graphs $\hat{G}_H, \hat{G}_V$ encoded in a matrix $\mathbf{M}_k \in \{-1,0,1\}^{N \times N}$ (upper triangle: $\hat{G}_H$; lower triangle: $\hat{G}_V$; signed by edge direction, $0$ if unconstrained). From the empirical per-cell distribution across the $K$ candidates,
\begin{equation}
P_{i,j}(v) = \frac{1}{K} \sum_{k=1}^{K} \mathbb{I}\left((\mathbf{M}_k)_{i,j} = v\right), \quad v \in \{-1, 0, 1\},
\end{equation}
we define the \textbf{Topological Entropy} (in bits/cell) as the average Shannon entropy over all $N(N-1)$ off-diagonal cells:
\begin{equation}
\mathcal{H}_{topo}(\mathcal{X}) = -\frac{1}{N(N-1)} \sum_{i \neq j} \sum_{v} P_{i,j}(v) \log_2 P_{i,j}(v).
\end{equation}
Here, $\mathcal{H}_{topo} = 0$ indicates complete topological rigidity, while higher values reflect richer variation in relative block arrangement. By construction, $\mathcal{H}_{topo}$ is invariant to translation and joint uniform scaling of the layout and die outline.
\section{Results}

\subsection{Experiments on FloorSet} 

%We test the flow model and the impact of the legalizer using the 100 samples from the test partition of FloorSet-Lite. For each of the 100 samples in the FloorSet test partition, we selected the best candidate (according to a defined score) from a pool of 200 (50 candidates across 4 models). The final results can be seen in Figure \ref{fig:metrics_floorset}. The final candidate winners post-legalization come from \texttt{flow2\_hpwl} (58 samples), \texttt{ensemble\_avg} (25 samples), and \texttt{ensemble\_greedy} (17 samples).

% We evaluate the flow-based generator and the effect of legalization on the 100-instance FloorSet-Lite test partition. For each instance, we generate a pool of 200 candidate floorplans, consisting of 50 candidates from each of the four model variants. After passing these through the legalizer, the successfully legalized candidates are ranked using a balanced score based on normalized HPWL, layout area, and constraint-violation metrics. We select the highest-scoring candidate for each instance. Across the 100 instances, these top candidates originate from \texttt{flow2\_hpwl} (58 instances), \texttt{ensemble\_avg} (25 instances), and \texttt{ensemble\_greedy} (17 instances). The same score is also used to rank candidates before legalization, the metrics from top-ranked pre and post legalization floorplans are available in Figure~\ref{fig:metrics_floorset}.

We evaluate the flow-based generator and the effect of legalization on the 100-instance FloorSet-Lite test partition. For each instance, we generate a pool of 200 candidate floorplans, consisting of 50 candidates from each of the four model variants (Section~\ref{sec:sampling_and_guidance}). Candidates are ranked both before and after legalization using a balanced score based on normalized HPWL, layout area, and constraint-violation penalties. The score formulation is provided in Appendix~\ref{app_A:candidate_selection}. Figure~\ref{fig:metrics_floorset} compares the metrics of these top-ranked pre- and post-legalization floorplans. %By selecting the highest-scoring post-legalized candidates for each instance, we find that the final top candidates originate from \texttt{flow2\_hpwl} (58 instances), \texttt{ensemble\_avg} (25 instances), and \texttt{ensemble\_greedy} (17 instances).
The highest-scoring legalized candidates originate from \texttt{flow2\_hpwl} (58 instances), \texttt{ensemble\_avg} (25 instances), and \texttt{ensemble\_greedy} (17 instances).

\begin{figure}[t]
\centering
\includegraphics[width=\columnwidth]{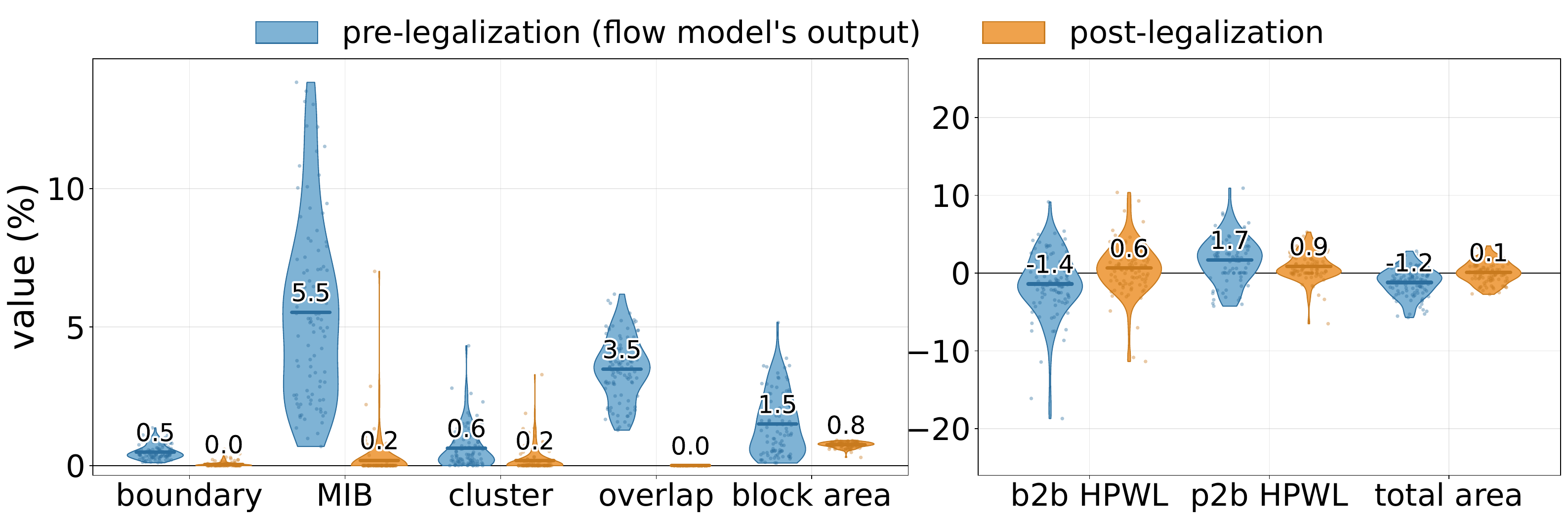} % Reduce the figure size so that it is slightly narrower than the column.
\caption{
%Left: Constraint violations (0 indicates no violations). Right: Optimization metrics (lower is better; 0 represents the FloorSet golden solution).  The distributions compare the flow model's output pre-legalization (left, blue) to the final post-legalization results (right, orange), with horizontal bars indicating the mean.
Constraint violations (left; zero indicates no violation) and
optimization metrics (right; lower is better). Values are reported
relative to the corresponding FloorSet reference, with zero indicating
equal performance. Blue and orange distributions denote pre- and
post-legalization candidates, respectively; horizontal bars indicate
the mean.
}
\label{fig:metrics_floorset}
\end{figure}
%Crucially, the final legalized candidates achieve zero overlap and close-to-zero constraint violation. Regarding the optimization metrics, they are very close to the golden solution on average, with several even outperforming it. Combined with a high average legalizer success rate of 93.42\%, these results show the exceptional quality of our generated floorplans as initial points for the downstream tool.
The post-legalization candidates achieve zero overlap and substantially
reduced violations of the soft constraints. Their HPWL and layout
area remain close to the FloorSet references on average, with several
candidates improving upon the corresponding reference values. The
legalizer succeeds on 93.42\% of the total evaluated inputs, indicating that the candidates generated by the flow model generally provide effective initializations for downstream optimization.

\begin{figure}[t]
\centering
\includegraphics[width=\columnwidth]{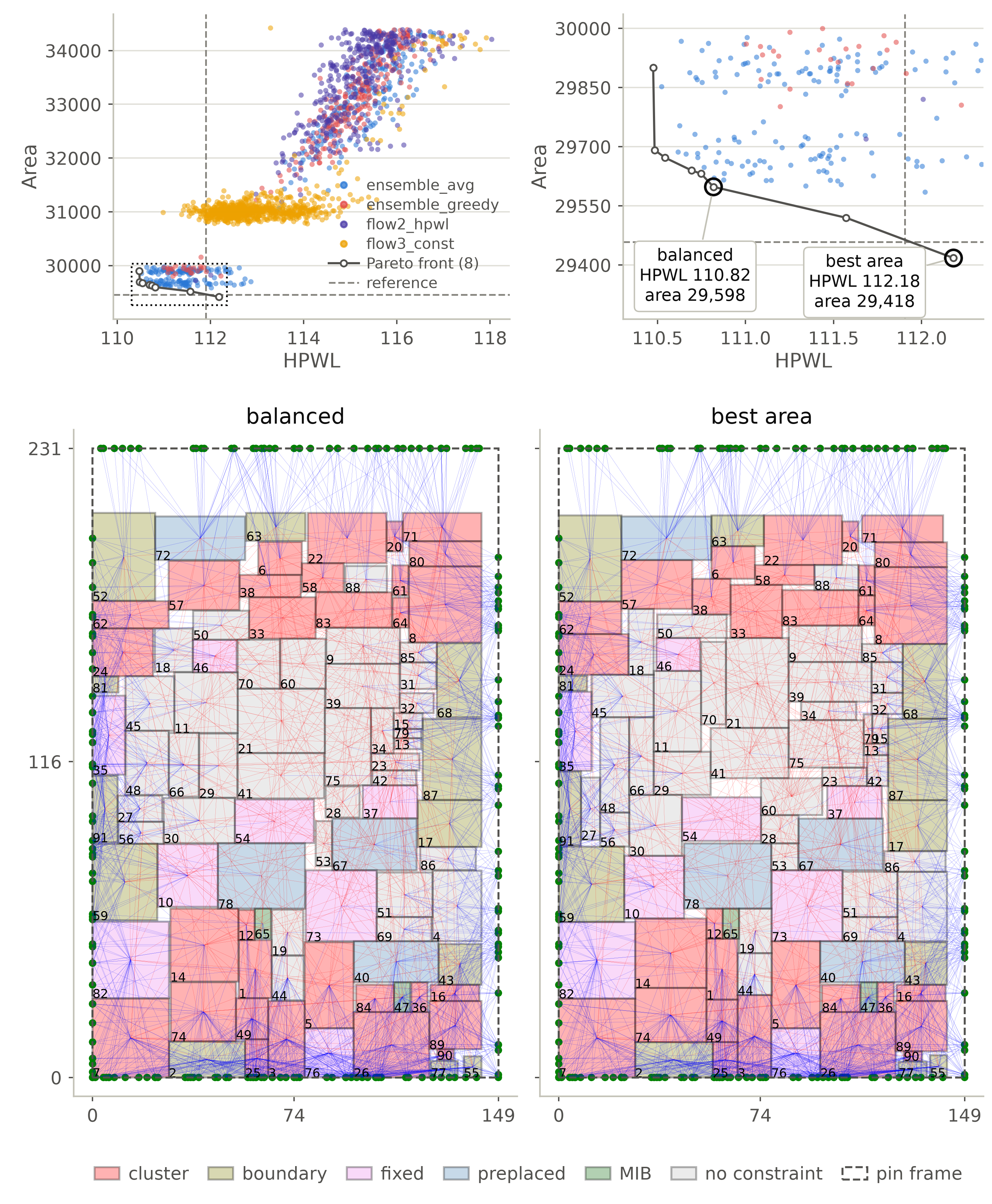} % Reduce the figure size so that it is slightly narrower than the column.
\caption{
%We took sample 70 from \texttt{FloorSet-Lite} and generated 1000 candidate floorplans with each model. (Top) Every dot in the plot represents a legalized floorplan. (Bottom-left) Candidate with a balanced HPWL and area in the Pareto frontier. (Bottom-right) Candidate with the lowest area. Some constraints are slightly violated: area budget shortfall is capped at 1\%, and some clusters are slightly disconnected.
Candidate diversity for FloorSet-Lite instance 70,
using 1,000 generated layouts per model. (Top) Post-legalization
candidates in the HPWL-area objective space. (Bottom-left) A
representative Pareto-optimal candidate balancing HPWL and area.
(Bottom-right) The candidate with the smallest area.}
\label{fig:diversity_floorplans}
\end{figure}

One key aspect that makes this hybrid pipeline especially powerful is the speed: on a single NVIDIA H100 GPU, generating one candidate with the flow model (50 midpoint steps) takes $0.95 \pm 0.33$\,s when sampled on its own.  Because inference uses a fixed-step ODE solver, generation time remains approximately stable independent of the instance difficulty. On the other hand, a legalizer solve takes $42.0 \pm 62.0$\,s on average on one Intel Sapphire Rapids 8460Y+ CPU core. Its runtime distribution is strongly right-skewed, with a median of $16.0$\,s, a minimum of $0.77$\,s, and a maximum of $349.6$\,s; a small number of difficult instances reach the iteration limit. Crucially, both stages are highly parallel, as candidates are independent: sampling all 200 candidates of an instance as one batch takes ${\sim}7$\,s and ${\sim}2$\,GB of GPU memory (equivalent to ${\sim}0.035$\,s per candidate), while legalization with 76 workers takes ${\sim}2.2$\,min vs. ${\sim}2.3$\,h serially.

FlowFloor's fast inference enables sampling large, diverse candidate pools for a single floorplanning instance. To illustrate this, we generated 1,000 candidates each for four instances spanning a range of problem sizes: samples 10, 40, 70, and 99 (with 31, 61, 91, and 120 blocks, respectively). Figure~\ref{fig:diversity_floorplans} plots these candidates for sample 70 in the HPWL--area space alongside the resulting Pareto frontier, while the plots for the remaining samples appear in Appendix~\ref{app_A:candidate_selection}. This frontier exposes the tradeoff between HPWL and layout area, enabling candidate selection according to user-specific priorities. Figure~\ref{fig:best_candidate_hpwl_area} in the same appendix further shows how the HPWL and area of the top-ranked candidate shift depending on the chosen ranking criterion. We also analyze diversity using our diversity metric in Section~\ref{sec:diversity_findings}.

Aside from the initial baselines by the FloorSet authors~\cite{mallappa2024floorsetvlsifloorplanning}, which primarily illustrate the benchmark's difficulty, \cite{huang2026toward} is the only prior work reporting quantitative results on FloorSet. In Appendix~\ref{sec:comparison_floorset}, we compare against their analytical floorplanner on the FloorSet-Lite subset they evaluate (11 samples), and further report all our per-sample results in Table~\ref{tab:per_design_floorset}.

\subsection{Ablation on FlowFloor Components} \label{sec:main_ablation_study}

We ablate two axes: the base distribution $p_{init}$ (uniform, Gaussian, or input-informed) and how samples are used (passed directly to the legalizer, generated by \texttt{flow1}, or generated by the full FlowFloor curriculum), plus one column adding the best direct-guidance setting (Appendix~\ref{app_A:floorset_guid_ablation}) to informed \texttt{flow1}. All configurations share the same 200-candidate budget (motivated by Table~\ref{tab:sweep_budget}), legalizer, and selection rule. Results appear in Table~\ref{tab:ablation_table}.

\begin{table*}[t]
\centering
\small
\caption{Ablation on 100 FloorSet-Lite designs (200 candidates each, post-legalization). Unif./Gauss./Inf. denote the prior. The FlowFloor pool combines two checkpoints with their greedy and averaged ensembles (50 each). Top rows: constraint violations (\% of design; 0 = none). Bottom rows: signed \% gap to reference (lower is better). Bold marks the best value per row. $^{\dagger}$Averaged over the 89 designs whose pin-to-block nets carry $\ge 0.5\%$ of reference wirelength (uninformative below that); other rows use all 100.}
\setlength{\tabcolsep}{4pt}
\begin{tabular}{lcccccccccc}
\toprule
& \multicolumn{3}{c}{Base distribution only}
  & \multicolumn{4}{c}{\texttt{flow1} (FM loss only)}
  & \multicolumn{3}{c}{FlowFloor (curriculum)} \\
\cmidrule(lr){2-4}\cmidrule(lr){5-8}\cmidrule(lr){9-11}
Metric (\%) & Unif. & Gauss. & Inf.
            & Unif. & Gauss. & Inf. & Inf.+guid.
            & Unif. & Gauss. & Inf. \\
\midrule
Boundary        & 38.63 & 37.28 &  3.28 &  2.85 &  2.32 & 0.11 & 0.12 &  2.44 &  2.35 & \textbf{0.05} \\
MIB             &  4.43 &  5.77 &  1.92 &  0.15 &  0.27 & \textbf{0.14} & 0.20 &  0.24 &  0.15 & 0.19 \\
Cluster         & 33.68 & 31.24 &  4.93 &  3.88 &  3.99 & 0.29 & 0.46 &  4.14 &  3.97 & \textbf{0.18} \\
Overlap         &  3.51 &  4.26 &  1.83 &  0.01 &  \textbf{0.00} & \textbf{0.00} & \textbf{0.00} &  \textbf{0.00} &  \textbf{0.00} & \textbf{0.00} \\
Block area      &  5.77 &  6.40 &  4.20 &  0.76 &  0.78 & \textbf{0.73} & 0.75 &  0.76 &  0.76 & 0.75 \\
\midrule
b2b HPWL        & 121.15 & 113.65 & 50.81 & 17.20 & 16.04 & 1.67 & 1.30 & 14.94 & 13.31 & \textbf{0.63} \\
p2b HPWL$^{\dagger}$ & 371.24 & 353.85 & 16.57 & 29.60 & 25.13 & \textbf{0.78} & 1.50 & 25.52 & 24.76 & 0.87 \\
Total HPWL      & 141.96 & 133.95 & 46.73 & 18.24 & 16.57 & 1.69 & 1.48 & 15.81 & 14.26 & \textbf{0.81} \\
Total area      &  22.88 &  23.45 & 21.84 &  6.59 &  6.06 & 0.64 & 0.89 &  5.56 &  4.93 & \textbf{0.08} \\
\bottomrule
\end{tabular}
\label{tab:ablation_table}
\end{table*}

\begin{table}[t]
  \centering
  \caption{Best-of-$B$ post-legalization gap to the reference for informed FlowFloor over 100 FloorSet-Lite designs. For $B<200$: mean $\pm$ std over 500 random sub-pools of the 200 candidates ($\dagger$: full pool). Diminishing gains above $B=100$ show $B=200$ captures nearly all headroom.}
  \begin{tabular}{cccc}
    \toprule
    $B$ & Legal & Total HPWL \% & Area \% \\
    \midrule
    1   & 93\%  & $4.40 \pm 0.31$ & $4.20 \pm 0.38$ \\
    4   & 99\%  & $2.89 \pm 0.18$ & $2.06 \pm 0.20$ \\
    16  & 100\% & $1.75 \pm 0.12$ & $1.08 \pm 0.11$ \\
    50  & 100\% & $1.22 \pm 0.10$ & $0.57 \pm 0.10$ \\
    100 & 100\% & $0.97 \pm 0.08$ & $0.33 \pm 0.08$ \\
    \textbf{200}$^\dagger$ & 100\% & $0.81$ & $0.08$ \\
    \bottomrule
  \end{tabular}
  \label{tab:sweep_budget}
\end{table}

\paragraph{Most of the gain comes from the flow model.}
Legalization and best-of-200 selection alone cannot solve the task: although the informed prior sharply reduces boundary ($37.28\rightarrow3.28$), cluster ($31.24\rightarrow4.93$), and p2b HPWL ($353.85\rightarrow16.57$), which coincide with the conditions the informed noise exploits most, no base distribution suffices on its own. Adding \texttt{flow1} yields the largest jump in the table across every prior, cutting total HPWL by an order of magnitude ($46.73\% \rightarrow 1.69\%$ informed) and slashing total area ($21.84\% \rightarrow 0.64\%$ informed).

\paragraph{The informed prior still matters once a flow model is trained.}
What matters is whether the source is design-informed, not the noise shape: uniform and Gaussian priors perform closely under both \texttt{flow1} and FlowFloor, while the informed prior outperforms them by roughly an order of magnitude. Under FlowFloor, it cuts total HPWL to $0.81\%$ (vs.\ $15.81\%$/$14.26\%$), total area to $0.08\%$ (vs.\ $5.56\%$/$4.93\%$), and drives boundary ($0.05\%$ vs.\ $\ge 2.35\%$) and cluster ($0.18\%$ vs.\ $\ge 3.97\%$) violations near zero.

\paragraph{Direct guidance does not pay for itself.}
Adding the strongest direct-guidance setting (Appendix~\ref{app_A:floorset_guid_ablation}) to informed \texttt{flow1} trades a modest total HPWL gain ($1.69\% \rightarrow 1.48\%$) for worse area ($0.64\% \rightarrow 0.89\%$) and higher soft-constraint violations, especially cluster ($0.29\% \rightarrow 0.46\%$).

\paragraph{Curriculum learning yields the best results.}
Combining curriculum-trained checkpoints with greedy and averaged ensembles improves over \texttt{flow1} across all priors. On the informed prior, FlowFloor halves total HPWL ($1.69\% \rightarrow 0.81\%$) and brings total area to near-parity with the reference ($0.64\% \rightarrow 0.08\%$), while further reducing boundary ($0.11\% \rightarrow 0.05\%$) and cluster ($0.29\% \rightarrow 0.18\%$) violations. Uninformed priors see consistent gains as well.

\subsection{Trajectory Straightness} \label{sec:straightness}

The key ingredient that enables our curriculum learning approach for single-step $\hat{z}$ prediction is the straightness of the trajectories learned by \texttt{flow1}. Because \texttt{flow2\_hpwl} and \texttt{flow3\_const} are each initialized from the previous stage, this property must also survive every stage of the curriculum to keep the Equation~\ref{eq:one_step_estimate} estimate reliable.

We quantify straightness with three metrics, following \cite{mini_traj_curv, bansal2026on} (full definitions and estimation details are in Appendix~\ref{App_A:curvature}). The average straightness $\gamma_1$ is the mean squared acceleration of the learned velocity along the trajectory, and the piecewise straightness $\gamma_{2,T}$ is its worst case over any interval of a $T$-step grid. The straightness gap $S$ measures how far the instantaneous velocity deviates from the net displacement $X_1 - X_0$, which directly reflects the error incurred by a single extrapolation step such as Equation~\ref{eq:one_step_estimate}.

We compare each informed model against its counterpart trained with uniform source noise, and the informed variants yield much straighter paths across all three stages: $\gamma_1$ is 6--9$\times$ lower, $\gamma_{2,T}$ is 4--5$\times$ lower, and $S$ is 6--7$\times$ lower. The curriculum also preserves most of the straightness for the informed variants: from \texttt{flow1} to \texttt{flow3\_const}, $\gamma_1$ rises only from $0.64$ to $0.73$, and $S$ even decreases (from $9.4\times10^{-4}$ to $7.1\times10^{-4}$). The piecewise straightness $\gamma_{2,T}$ degrades from $30.4$ to $45.2$, but remains well below that of any uniform-noise model ($157.7$--$184.8$).

Straighter trajectories also make sampling cheaper. We measure the number of Euler steps needed to match a 200-step reference within a given tolerance. Informed models need 1.6--2.5$\times$ fewer steps to reach an RMS coordinate error of at most $1\%$ of the die or an HPWL within $0.5\%$, and up to $4\times$ fewer steps to reach an overlap within $0.5\%$. Table~\ref{tab:curvature_results} in Appendix~\ref{App_A:curvature} reports all straightness metrics and step counts for each informed model and its uniform-noise counterpart, and Figure~\ref{fig:4_1_1_samp_70_center_traces} (Appendix~\ref{app_A:media}) visualizes the resulting near-linear center trajectories. Finally, these results suggest that fewer steps could be sufficient for single flows. We still use 50 midpoint steps, as this analysis excludes the combined dynamics of the ensembles and the cost remains low.

\subsection{Transferability: GSRC Benchmark} \label{sec:transferability_GSRC}

To broaden our evaluation beyond FloorSet and benchmark against prior learning-based methods (none of which support FloorSet's formulation), we evaluate cross-formulation transfer on the GSRC academic benchmark~\cite{gsrc}. Because GSRC differs substantially in structure, it serves as an out-of-distribution transfer test requiring three adaptations: (i) GSRC's hypergraphs must be converted via clique expansion to match our pairwise connectivity assumption, increasing edge density; (ii) GSRC lacks FloorSet's heterogeneous design constraints~\cite{mallappa2024floorsetvlsifloorplanning}, reducing the instance-specific information exploited by our structured initialization; and (iii) its fixed target utilization conflicts with the bottom-left packing bias and the approximately $20\%$ initial (pre-area-optimization) whitespace learned from FloorSet-Lite.

Under direct transfer, these formulation gaps degrade unguided performance. To compensate, we apply direct HPWL-only guidance (see Appendix~\ref{app_A:GSRC_direct_guid} for overlap-aware guidance ablations). At a guidance scale of $1.0$, post-legalization HPWL improves by $1.96\%$--$3.86\%$ across n10--n100 relative to FlowFloor's unguided baseline (full results in Appendix~\ref{app_A:GSRC_direct_guid}). However, stronger HPWL guidance introduces a clear overlap trade-off: pre-legalization overlap rises from $13.2\%$ to $36.2\%$, which reduces the legalization success rate from $54.4\%$ (unguided) to $24.3\%$ and $10.5\%$ at guidance scales of $0.7$ and $1.0$, respectively. Appendix~\ref{app_A:init_dist_better_emp_results} also presents an ablation showing that the informed prior outperforms the uniform FlowFloor variant in both guided and unguided settings.

\begin{table}[t]
  \centering
  \caption{Post-legalization HPWL on GSRC benchmark at 90\% utilization. Best results in bold. Values in parentheses show the ratio relative to the best result for each benchmark.}
  \label{tab:post-hpwl-gsrc}
  \setlength{\tabcolsep}{4pt}
  \renewcommand{\arraystretch}{0.95}
  \resizebox{\columnwidth}{!}{%
    \begin{tabular}{lrrr}
      \toprule
      Benchmark & Diff-ICCAD23 & UFO & Ours \\
      \midrule
      n10  &          34,599 (1.044)  &          36,398 (1.098)  & \textbf{33,154 (1.000)} \\
      n30  &  \textbf{99,561 (1.000)} &         102,100 (1.026)  &        101,093 (1.015)  \\
      n50  &         124,546 (1.002)  & \textbf{124,300 (1.000)} &        131,887 (1.061)  \\
      n100 & \textbf{190,323 (1.000)} &         195,200 (1.026)  &        217,076 (1.141)  \\
      \bottomrule
    \end{tabular}
  }
\end{table}

Table~\ref{tab:post-hpwl-gsrc} compares our guided model (scale $1.0$) against UFO~\cite{lin2011ufo} and the ICCAD'23 analytical floorplanner~\cite{huang2023handling} with diffusion-based initialization~\cite{het_Graph_Network_Floorplanning} under the $10\%$ whitespace setting. Notably, the diffusion pipeline predicts only initial block positions and delegates block shapes and legalization to the analytical solver. Despite this harder transfer setup, our method remains competitive on smaller circuits, outperforming both baselines on n10 and UFO on n30, while the gap widens as circuit size scales to n100.

\subsection{Diversity Findings} \label{sec:diversity_findings}

In our experiments, $\mathcal{H}_{\text{topo}}$ proved sensitive to the number of blocks $N$, because its normalization term scales as $N^2$ (see Appendix~\ref{app_A:diversity} for a full discussion). Thus, we leave $\mathcal{H}_{\text{topo}}$ as a measure to compare methods on the same instances and pool size, and focus on the \textbf{per-sample} topological diversity retention ratio $\mathcal{R}_{\text{topo,j}} =\mathcal{H}_{\text{topo}}(p_{\text{gen,j}}) /\mathcal{H}_{\text{topo}}(p_{\text{init,j}})$, where $p_{\text{init,j}}$ and $p_{\text{gen,j}}$ are the initial and generated candidate distributions for sample $j$. A higher $\mathcal{R}_{\text{topo}}$ indicates that a larger fraction of the initial topological diversity is preserved, which largely carries over post-legalization given the legalizer's fixed constraint graphs (Section~\ref{sec:legalizer}). Crucially, $\mathcal{R}_{\text{topo}}$ is robust to block count but is only comparable between models sharing  $p_{\text{init}}$, as in our study.

\begin{table}[t]
  \centering
  \small
  \caption{Topological diversity retention ratio $\mathcal{R}_{topo,j}$ (median and 10th/25th/75th/90th percentiles) across 100 FloorSet-Lite designs. Each model generates $K=200$ candidates from shared base-noise draws.}
  \setlength{\tabcolsep}{4pt}
  \begin{tabular}{@{}lccccc@{}}
    \toprule
    Model & $Q_{10}$ & $Q_{25}$ & Median & $Q_{75}$ & $Q_{90}$ \\
    \midrule
    \texttt{flow2\_hpwl}   & \textbf{0.451} & \textbf{0.570} & \textbf{0.655} & \textbf{0.743} & \textbf{0.822} \\
    \texttt{ensemble\_greedy}      & 0.427 & 0.538 & 0.609 & 0.715 & 0.763 \\
    \texttt{ensemble\_avg}         & 0.353 & 0.459 & 0.531 & 0.620 & 0.704 \\
    \texttt{flow3\_const} & 0.350 & 0.419 & 0.529 & 0.606 & 0.677 \\
    \bottomrule
  \end{tabular}
  \label{tab:floorset_diversity}
\end{table}

Table~\ref{tab:floorset_diversity} reports results for candidate pools of size $K=200$, at which the ratio has converged (shown in Appendix~\ref{app_A:diversity}). A ratio below 1 means that the flow maps distinct starting points onto fewer topologies. All models retain roughly half to two-thirds of the initial topological diversity. \texttt{flow2\_hpwl} retains the most (median 0.655), followed by \texttt{ensemble\_greedy} (0.609), \texttt{ensemble\_avg} (0.531) and \texttt{flow3\_const} (0.529). Training with the additional objectives (\texttt{flow3\_const}) therefore makes the outputs more uniform. Averaging the two velocity fields brings diversity down to the level of the less diverse model, whereas greedy switching between them keeps most of it.

Because our initial distribution is informed rather than pure noise, $\mathcal{R}_{topo,j}$ can be sensitive to certain structures, so extreme values warrant case-by-case inspection. For example, in sample~5, 24 of 26 blocks have p2b connections, making $p_{\text{init}}$ highly structured, which causes \texttt{flow2\_hpwl} to reach $\mathcal{R}_{topo,5} = 1.048$. This is the only case where generated diversity exceeds that of the initial distribution.

\subsection{Ablation on Curriculum Learning}

To test whether the intermediate HPWL stage can be skipped, we train a variant, \texttt{flow2\_multi\_obj}, directly from \texttt{flow1} using the exact hyperparameters and compute budget of \texttt{flow2\_hpwl}, but optimizing the full multi-objective loss of \texttt{flow3\_const} (Equation~7). With 10 generated candidates per FloorSet-Lite test instance, \texttt{flow2\_multi\_obj} reduces overlap from $4.49\%$ to $0.87\%$ relative to \texttt{flow2\_hpwl}, but degrades b2b HPWL from $-2.18\%$ to $+7.18\%$ (vs. reference) and worsens layout area from $-1.79\%$ to $+7.95\%$.

We hypothesize that introducing competing area and overlap gradients (Section~4.1.3) before wirelength trajectories stabilize hinders optimization. Staging \texttt{flow2\_hpwl} first establishes reliable wirelength-oriented trajectories, allowing the lower-learning-rate \texttt{flow3\_const} stage to add geometric penalties without substantially degrading HPWL. 
\section{Conclusion \& Limitations}

We introduced FlowFloor, a flow-matching framework for constrained VLSI floorplanning that jointly generates block positions and shapes. Encoding constraints and connectivity into an instance-informed prior yields straighter trajectories and higher-quality layouts than uninformative priors, while keeping single-step estimates reliable for staged, objective-aware curriculum learning. Paired with an optimization-based legalizer, FlowFloor matches Intel's FloorSet-Lite references within $0.81\%$ total HPWL and $0.08\%$ area on average, eliminating hard-constraint violations and yielding diverse HPWL--area Pareto fronts. Ablations confirm the flow model, informed prior, and curriculum are essential.

Cross-benchmark evaluations on GSRC show encouraging signs of transferability despite substantial differences in connectivity, utilization, and constraints. Limitations include the CPU-based legalizer bottleneck, the fixed capacity of $N=120$ blocks, and the restriction to rectangular rather than rectilinear (L/T-shaped) geometries. Future work will address scaling to larger, non-rectangular designs and improving cross-benchmark transfer and topological diversity without sacrificing solution quality.

\section*{Acknowledgements}

This work is supported by the AI4S fellowships awarded to Gokcen Kestor, Emanuele Parisi, and Miquel Albertí Binimelis as part of the “Generación D” initiative, Red.es, Ministerio para la Transformación Digital y de la Función Pública, for talent attraction (C005/24-ED CV1), funded by the European Union NextGenerationEU funds, through PRTR. It is also partially supported by the ELLIOT project (EU Horizon Europe Grant No. 101214398), by grant PID2023-146511NB-I00 (MICIU/AEI/10.13039/501100011033 and ERDF/EU), and by grant PCI2026-177436-1 (MICIU/AEI/10.13039/501100011033 and the European Union). ODE4EC-DIG has received funding from the Chips Joint Undertaking under Grant Agreement No. 101252715. Finally, it is carried out with the support of the Departament de Recerca i Universitats of the Generalitat de Catalunya, through the research group grants 2025 SGR 00874 (UPC CAP) and 2025 SGR 00740 (ACAP). We thank the Si2 Coalition for continued discussions and feedback. We thank BSC Operations for technical support.

% \section*{AI Use Statement}

% During the preparation of this work, the authors used Claude Code to assist with software development and code implementation, and Google Gemini to improve the readability and language of the manuscript. All code and text have been thoroughly inspected and validated by the authors, who take full responsibility for the accuracy, integrity, and final content of the publication.

\bibliography{references}
\bibliographystyle{icml2027}

%%%%%%%%%%%%%%%%%%%%%%%%%%%%%%%%%%%%%%%%%%%%%%%%%%%%%%%%%%%%%%%%%%%%%%%%%%%%%%%
%%%%%%%%%%%%%%%%%%%%%%%%%%%%%%%%%%%%%%%%%%%%%%%%%%%%%%%%%%%%%%%%%%%%%%%%%%%%%%%
% APPENDIX
%%%%%%%%%%%%%%%%%%%%%%%%%%%%%%%%%%%%%%%%%%%%%%%%%%%%%%%%%%%%%%%%%%%%%%%%%%%%%%%
%%%%%%%%%%%%%%%%%%%%%%%%%%%%%%%%%%%%%%%%%%%%%%%%%%%%%%%%%%%%%%%%%%%%%%%%%%%%%%%
\newpage
\appendix
\renewcommand{\topfraction}{0.9}
\renewcommand{\textfraction}{0.07}
\renewcommand{\floatpagefraction}{0.85}
\onecolumn

\let\addcontentsline\ICMLorigaddcontentsline   % re-enable ToC entries from here on
\tableofcontents
\clearpage 

\section{Supplementary Experiments}\label{app_A:general}

\subsection{Candidate Selection and HPWL--Area Tradeoff} \label{app_A:candidate_selection}

FlowFloor runs legalization on all 200 candidates generated across the four model variants \texttt{flow2\_hpwl}, \texttt{flow3\_const}, \texttt{ensemble\_avg}, and \texttt{ensemble\_greedy} (50 candidates each). With a 93.42\% legalizer success rate, this process yields a large pool of feasible solutions. While any candidate along the Area–HPWL Pareto front is valid, and the final selection ultimately depends on the user's specific design priorities, we require a standardized criterion to report representative metrics. To achieve a balanced trade-off between area and wirelength without relying on reference-based metrics, we rank the candidates using a min-max normalized score computed independently over each candidate pool:
$$
\text{Score} = 0.5 \cdot \text{minmax(HPWL)} + 0.5 \cdot \text{minmax(Area)} + \sum_{v \in \mathcal{V}} w_v \cdot \text{violation}_v
$$
where $\mathcal{V} = \{\text{overlap}, \text{containment}, \text{boundary}, \text{MIB}, \text{cluster}, \text{fix\_preplaced}, \text{area\_budget}\}$ represents the set of constraint violations with corresponding weights $w_v = (7, 2, 1, 3, 3, 2, 1)$. Although the legalizer strictly enforces the hard constraints, guaranteeing zero overlap, zero containment violations, and an area budget within 1\% (see Section~\ref{sec:floorplanning_formulation} for the problem formulation), we retain these terms in the ranking objective as an additional safeguard. Furthermore, because we apply this identical ranking criterion to report pre-legalization results in Figure~\ref{fig:metrics_floorset}, the penalty terms are essential there to prevent far-from-feasible layouts, especially on overlap, which is the hardest to deal with (see Section~\ref{sec:transferability_GSRC} for the impact of overlap under direct guidance on GSRC).

\begin{figure}[htbp]
  \centering
  \includegraphics[width=\textwidth]{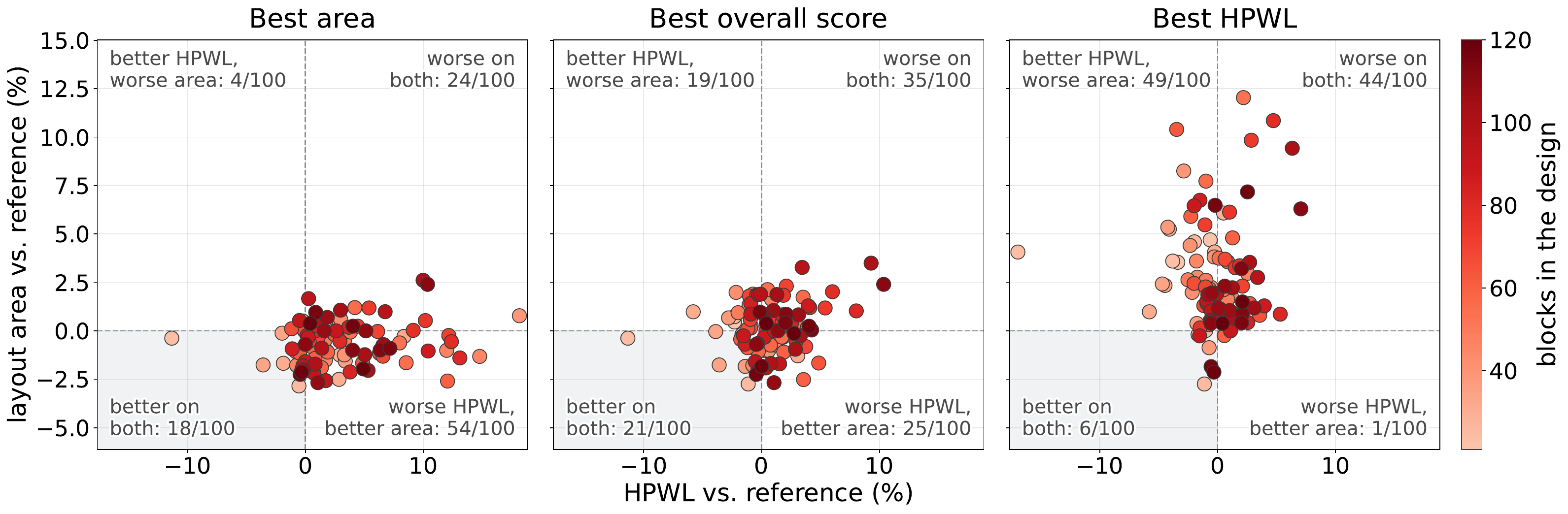}
  \caption{Post-legalization HPWL and layout area of the selected candidate across all 100 FloorSet test designs, reported as percentage differences relative to the FloorSet reference solution (origin). Each panel uses a different rule to pick the candidate from each design's pool: lowest area (left), lowest overall score, i.e. the equal-weight combination of HPWL and area plus violation penalties (centre), and lowest HPWL (right). Colour encodes the number of blocks in the design. The shaded quadrant holds the designs that beat the reference on both objectives. Choosing on a single objective trades away the other. The score-based selection balances the two and beats the reference on both objectives in 21/100 designs.}
  \label{fig:best_candidate_hpwl_area}
\end{figure}

\begin{figure}[htbp]
  \centering
  \includegraphics[width=\textwidth]{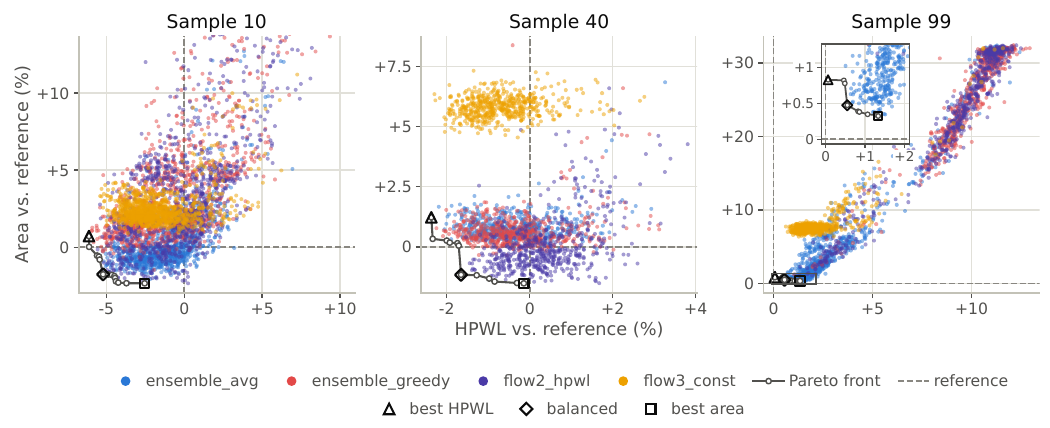}
  \caption{HPWL--area tradeoff of the legalized candidates for three FloorSet-Lite test samples (see Figure~\ref{fig:diversity_floorplans} for sample 70). Each dot is one valid layout, coloured by the model that generated it: \texttt{flow2\_hpwl}, \texttt{flow3\_const}, and their two ensembles (\texttt{ensemble\_avg}, \texttt{ensemble\_greedy}). For these plots, we generated 1000 candidates per model variant rather than the standard 50. Axes show percentage differences relative to the ground-truth reference solution (intersection of dashed lines), where the lower-left quadrant outperforms the reference on both objectives. The solid curve denotes the Pareto front, and markers highlight the best-HPWL ($\triangle$), best-area ($\square$), and the balanced layout ($\diamond$). Sample~10 omits 132 sparse outliers above $+13\%$ area.}
\label{fig:tradeoff_samples_10_40_99}
\end{figure}

Figure~\ref{fig:best_candidate_hpwl_area} illustrates the impact of the candidate selection criterion across all 100 FloorSet test designs. Selecting strictly for a single objective penalizes the competing metric: choosing the lowest-area candidate beats the reference area in 72/100 designs at the cost of worsening HPWL in 78/100, whereas choosing the lowest-HPWL candidate improves wirelength in 55/100 designs while increasing area in 93/100. By contrast, our equal-weight score balances both objectives, outperforming the reference solution on both HPWL and area simultaneously in 21/100 designs. To examine how individual model variants populate this Pareto front, Figure~\ref{fig:tradeoff_samples_10_40_99} visualizes expanded pools of 1,000 legalized candidates per variant across three representative FloorSet-Lite test designs (see Figure~\ref{fig:diversity_floorplans} for Sample~70).

\subsection{Direct Guidance FloorSet Ablation} \label{app_A:floorset_guid_ablation}

\begin{table}[htbp]
  \centering
  \caption{Post-legalization results of gradient guidance on the FloorSet-Lite test set (100 designs, best legalized candidate out of 200 per design, mean over designs). Columns: FlowFloor (curriculum learning) vs. \texttt{flow1} with three guidance term sets at scales $\lambda \in \{0.5, 1.0\}$. \textsc{Hpwl}: b2b HPWL only. \textsc{Hpwl+Ovl}: b2b HPWL (ramped down) plus overlap (ramped up). \textsc{Full}: b2b and p2b HPWL, overlap, area, and global area. Legalized is the share of candidates the legalizer solves. $^\dagger$p2b HPWL is averaged over the 89 of 100 designs whose p2b nets carry at least 0.5\% of the design's reference wirelength; below that threshold the denominator is near zero and the normalized percentage is uninformative. Every other row uses all 100 designs. Best in bold, second best underlined.}
  \label{tab:guidance_floorset}
  \setlength{\tabcolsep}{6pt}
  \begin{tabular}{lccccccc}
    \toprule
    \multirow{2}{*}{Metric (\%)}
      & FlowFloor & \multicolumn{2}{c}{\textsc{Hpwl}}
      & \multicolumn{2}{c}{\textsc{Hpwl+Ovl}} & \multicolumn{2}{c}{\textsc{Full}} \\
    \cmidrule(lr){2-2} \cmidrule(lr){3-4} \cmidrule(lr){5-6} \cmidrule(lr){7-8}
      & no guid. & $\lambda=0.5$ & $\lambda=1.0$ & $\lambda=0.5$ & $\lambda=1.0$
      & $\lambda=0.5$ & $\lambda=1.0$ \\
    \midrule
    Boundary $\downarrow$     & \textbf{0.05} & 0.28 & 0.91 & 0.15 & 0.35 & \underline{0.12} & 0.24 \\
    MIB $\downarrow$          & \textbf{0.19} & 0.43 & 0.95 & 0.31 & 0.39 & \underline{0.20} & 0.26 \\
    Cluster $\downarrow$      & \textbf{0.18} & 1.08 & 2.26 & 0.53 & 0.71 & \underline{0.46} & 0.54 \\
    Overlap $\downarrow$      & \textbf{0.00} & 0.02 & 0.19 & \underline{0.01} & 0.02 & \textbf{0.00} & \textbf{0.00} \\
    Block area $\downarrow$   & \underline{0.75} & 0.84 & 1.38 & 0.78 & 0.77 & \underline{0.75} & \textbf{0.74} \\
    \midrule
    b2b HPWL $\downarrow$     & \textbf{0.63} & 2.85 & 3.70  & 1.51 & 2.16 & \underline{1.30} & 2.03 \\
    p2b HPWL$^\dagger$ $\downarrow$
                              & \textbf{0.87} & 5.41 & 12.94 & 3.78 & 6.42 & \underline{1.50} & 2.75 \\
    Total HPWL $\downarrow$   & \textbf{0.81} & 3.37 & 4.68  & 1.97 & 2.89 & \underline{1.48} & 2.24 \\
    Total area $\downarrow$   & \textbf{0.08} & 3.82 & 8.82  & 1.43 & 2.76 & \underline{0.89} & 2.33 \\
    \midrule
    Legalized $\uparrow$      & \textbf{93.4} & 76.4 & 75.4 & 85.6 & 81.4 & \underline{86.4} & 80.6 \\
    \bottomrule
  \end{tabular}
\end{table}

Table~\ref{tab:guidance_floorset} compares direct guidance applied to \texttt{flow1} against curriculum-trained FlowFloor after legalization. Although guidance substantially shortens pre-legalization wirelength (1.5--14.9\% below the reference vs.\ 0.7\% unguided), most of this gain is lost during legalization, and no guided setting matches the unguided baseline. Raising $\lambda$ from $0.5$ to $1.0$ packs blocks too tightly, lowering the legalization rate by 1.0--5.8 points and increasing the HPWL degradation during legalization (up to 21.4\% for \textsc{HPWL}), making $\lambda=1.0$ consistently worse than $\lambda=0.5$. The choice of guidance terms matters even more than scale: \textsc{HPWL} alone drives pre-legalization overlap to 12--19\% and performs worst overall.

Among guided configurations, \textsc{FULL} at $\lambda=0.5$ is best on nearly every metric. There are three plausible explanations. First, its pre-legalization candidates are the only guided ones that overlap less than the unguided baseline before legalization (2.60\% vs.\ 3.48\%): the overlap term, ramped up as sampling proceeds, and the area terms counteract the wirelength gradient, which pulls blocks together. This gives the highest guided Legalized rate (86.4\%). Second, it is the only term set that also guides p2b wirelength. \textsc{Hpwl} and \textsc{Hpwl+Ovl} shorten b2b nets by pulling blocks towards each other, which drags them away from their pins. Before legalization, their p2b HPWL is 9--43\% above the reference, while \textsc{Full} stays at the reference level (0.0\%), and the advantage remains after legalization. Third, because it also guides block sizes with explicit area terms, its total-area overhead stays below 1\%. 

Nevertheless, \textsc{FULL} still trails unguided FlowFloor, most notably on b2b HPWL (1.30\% vs.\ 0.63\%), total area (0.89\% vs.\ 0.08\%), and cluster violations (0.46\% vs.\ 0.18\%). Curriculum learning therefore remains the stronger strategy, while \textsc{FULL} serves as a viable training-free alternative if tuned per design.

\subsection{GSRC Findings on Direct Guidance} \label{app_A:GSRC_direct_guid}

\begin{table}[htbp]
  \centering
  \caption{Post-legalization results of direct guidance \textsc{HPWL} schedule on the GSRC benchmarks. Each run samples from the same pool of four model entries (two checkpoints and two ensembles), and each benchmark keeps the valid candidate with the lowest post-legalization HPWL. Guidance scale sweep with the same generation budget per run, pooled over six net-fanout filter settings (2.5--20\%). HPWL values are in $10^3$ units, with the signed gap (\%) to the unguided baseline of the same panel in parentheses. Leg.\ $\Delta$HPWL is the HPWL change caused by legalizing the selected candidate. Bold marks the best guided configuration in each row.}
  \label{tab:guidance_gsrc}
  \small
  \setlength{\tabcolsep}{8pt}
  \begin{tabular}{llccc}
    \toprule
    Metric & Bench. & FlowFloor & \multicolumn{2}{c}{\textsc{Hpwl} Guidance} \\
    \cmidrule(lr){3-3} \cmidrule(lr){4-5}
    & & $\lambda=0$ & $\lambda=0.7$ & $\lambda=1.0$ \\
    \midrule
    Best HPWL ($\times10^3$) $\downarrow$ & n10 & 33.9 & 33.3 ($-$1.85) & \textbf{33.2 ($-$2.34)} \\
     & n30 & 103.1 & 102.5 ($-$0.57) & \textbf{101.1 ($-$1.96)} \\
     & n50 & 137.2 & 135.1 ($-$1.51) & \textbf{131.9 ($-$3.86)} \\
     & n100 & 225.3 & 220.6 ($-$2.08) & \textbf{217.1 ($-$3.64)} \\
    \midrule
    Median HPWL ($\times10^3$) $\downarrow$ & n10 & 35.4 & 34.2 ($-$3.32) & \textbf{34.1 ($-$3.60)} \\
     & n30 & 107.3 & 105.3 ($-$1.85) & \textbf{104.2 ($-$2.93)} \\
     & n50 & 139.5 & 135.1 ($-$3.17) & \textbf{133.8 ($-$4.10)} \\
     & n100 & 235.3 & 228.6 ($-$2.88) & \textbf{224.9 ($-$4.45)} \\
    \midrule
    Leg.\ $\Delta$HPWL (\%) $\downarrow$ & n10 & $-$3.2 & \textbf{+9.4} & +13.0 \\
     & n30 & +2.0 & \textbf{+9.2} & +16.0 \\
     & n50 & +3.3 & \textbf{+19.3} & +20.1 \\
     & n100 & +1.4 & \textbf{+11.4} & +13.1 \\
    \bottomrule
  \end{tabular}
\end{table}

We first did an initial GSRC ablation over four guidance schedules: \textsc{HPWL} (over the original hypergraph), \textsc{RAMP} (HPWL weight ramped $1\!\to\!0$ and overlap $0\!\to\!1$ over sampling time), \textsc{RAMP-OVL} ($0.7\!\to\!0$, $0.3\!\to\!1$), and \textsc{RAMP-HPWL} ($1\!\to\!0.3$, $0\!\to\!0.7$). This identified \textsc{HPWL} as the most promising setting, so we scaled it to a 2-hour wall time generation (7k candidates) across six net-fanout filters (2.5--20\%) to mitigate the edge explosion caused by the clique expansion (results in Table~\ref{tab:guidance_gsrc}). Stronger guidance shortens pre-legalization wirelength by 10.2--13.2\% ($\lambda=0.7$) and 13.1--16.1\% ($\lambda=1.0$), but raises pre-legalization overlap from 5--17\% to 32--42\%, cutting the average legalization rate from 54.4\% (unguided) to 24.3\% ($\lambda=0.7$) and 10.5\% ($\lambda=1.0$).

Despite this drop in legalization rate, \textsc{HPWL} at $\lambda=1.0$ achieves the lowest best and median post-legalization HPWL across all four benchmarks (1.96--3.86\% shorter than unguided): its raw wirelength gain survives legalization, and a 10.5\% success rate over a large pool still yields many valid layouts. Subsampling shows that the optimal scale depends on the sampling budget: $\lambda=1.0$ beats the unguided baseline with just 100 candidates on n10 and n100, but requires $\sim$4,000 on n30. Overall, GSRC transfer relies more heavily on the legalizer than FloorSet.

\subsection{Benefits of the Structured Initial Distribution} \label{app_A:benefits_init_dist}

Beyond the theoretical intuition, our informed initial distribution improves both training and sampling: better training dynamics, better-optimized layouts, and faster, more accurate sampling. To showcase this, we compare our results against a baseline trained under identical settings and compute budget (same curriculum learning), differing only in its use of a standard uniform source distribution.

\subsubsection{Better training dynamics} \label{app_A:better_training_dynamics}

\begin{figure}[htbp]
\centering
\includegraphics[width=0.6\columnwidth]{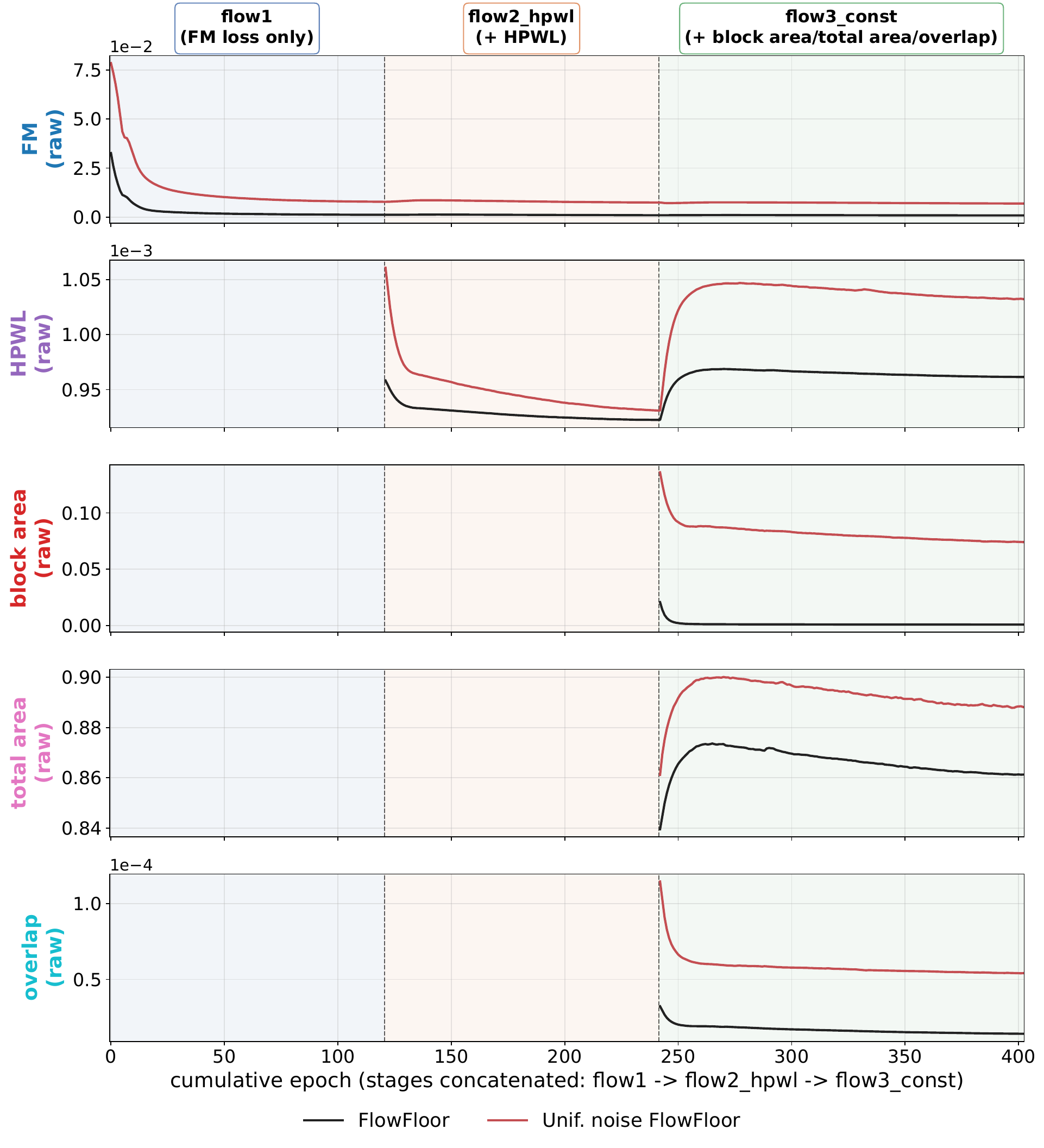}
\caption{Unnormalized validation losses of FlowFloor (black, informed source $p_{init}$) and an identically trained variant with a uniform source (red), shown over the three training stages concatenated along the x-axis: flow matching only (epochs 0--120), +\,HPWL (120--240), and +\,block area, total area and overlap (240--400). Unnormalized values are plotted because the per-run normalization used during training makes normalized losses incomparable across runs.}

\label{fig:val_loss_absolute_6_vs_8}
\end{figure}

Figure~\ref{fig:val_loss_absolute_6_vs_8} compares the unnormalized validation losses of FlowFloor and the identically trained variant that uses a uniform source distribution instead of the informed one. The uniform-noise model is worse on every term at every stage of the curriculum. Its conditional flow-matching loss starts $2.4\times$ higher ($7.8\cdot 10^{-2}$ vs. $3.3\cdot 10^{-2}$) and plateaus about $7.8\times$ above the informed model’s ($6.9\cdot 10^{-3}$ vs. $8.9\cdot 10^{-4}$). Although conditional flow matching losses are not directly comparable, such a big gap could be a symptom of a more ambiguous learning task. Because the regression target $z - x_0$ is not uniquely determined by $x$, i.e., several
source--data pairs $(x_0, z)$ pass through similar points $x$ at time $t$, the loss in Equation~\ref{eq:cfm_loss} admits a bias--variance decomposition~\cite{kim2026bettersourcebetterflow}:
\begin{equation*} \label{eq:cfm_decomposition}
\mathcal{L}_{CFM}(\theta)
= \underbrace{\mathbb{E}_{t,\, x \sim p_t}\!\left[ \Vert u_t^\theta(x) - u_t(x) \Vert^2 \right]}_{\text{approximation error}} \;+\; \underbrace{\mathbb{E}_{t,\, x \sim p_t}\!\left[ \operatorname{Var}\!\left( z - x_0 \mid x \right) \right]}_{\text{intrinsic variance}},
\end{equation*}
where $u_t(x) = \mathbb{E}\left[ z - x_0 \mid x \right]$ is the marginal velocity field and $\operatorname{Var}(\cdot \mid x)$ denotes the trace of the conditional covariance. The first term measures how well the network recovers $u_t$ and vanishes for a perfect model. The second term is independent of $\theta$ and is determined solely by the coupling between $p_{init}$ and $p_{data}$ (to what extent a conditioning $x_t$ uniquely determines the right coupling ($x_0,z$)), so it lower-bounds $\mathcal{L}_{CFM}$ and shifts whenever the source distribution $p_{init}$ is changed. Looking at the loss curves in Figure~\ref{fig:val_loss_absolute_6_vs_8}, it is fair to assume that the approximation error is close to 0, so the remaining gap measures the irreducible ambiguity in the learning task, suggesting that the informed variant determines a better-posed problem.

While the FM losses are not strictly commensurable across source distributions, the remaining objective terms are comparable because they are measured on the predicted layout in the same data space. During the HPWL stage, the uniform variant nearly closes the wirelength gap ($9.31\cdot10^{-4}$ vs.\ $9.22\cdot10^{-4}$, $+0.9\%$), but once the area and overlap terms are introduced, and with them the trade-off with the conflicting HPWL, the uniform variant sacrifices markedly more wirelength to accommodate them, finishing with $7.3\%$ higher HPWL. The largest gap appears in the per-block area term: informed FlowFloor reduces it by roughly $20\times$ to $1.0\cdot10^{-3}$, whereas the uniform variant levels off at $7.4\cdot10^{-2}$, about $74\times$ higher, with overlap ($3.8\times$) and total-area ($+3.1\%$) losses also worse. Altogether, the uniform source gives a harder transport problem.

\textit{Note: the objective terms are computed on the one-step estimate in Equation~\ref{eq:one_step_estimate}, which inherits the same ambiguity captured by the intrinsic variance of $\mathcal{L}_{CFM}$. This makes the uniform noise less suitable for our curriculum learning strategy, but in any case, the conclusion is the same: the informed noise distribution creates an easier training landscape.}

\subsubsection{Better empirical results} \label{app_A:init_dist_better_emp_results}

See the ablation study in Section~\ref{sec:main_ablation_study}, where uniform and informed FlowFloor variants are compared (Table~\ref{tab:ablation_table}). The informed variant performs better in all metrics at all curriculum stages. We also test if our informed $p_{init}$ has an impact on transferability. We repeat the same evaluation on GSRC with the uniform variant and observe worse performance in both guiding and no-guiding settings (see Table~\ref{tab:gsrc_unif_vs_informed}). 

\begin{table}[htbp]
\centering
\caption{Post-legalization HPWL on GSRC and legalization success rate for informed vs. uniform prior, with and without HPWL guidance (guidance scale of 1); parentheses give the ratio to the best HPWL (*).}
\label{tab:gsrc_unif_vs_informed}
\begin{tabular}{l c c c c c}
\hline
\textbf{Model} & \textbf{n10} & \textbf{n30} & \textbf{n50} & \textbf{n100} & \textbf{Legalization Success} \\
\hline
FlowFloor guid & 33,154 (1.000*) & 101,093 (1.000*) & 131,887 (1.000*) & 217,076 (1.000*) & 10.5\% \\
FlowFloor no guid & 33,947 (1.024) & 103,119 (1.020) & 137,184 (1.040) & 225,266 (1.038) & 54.4\% \\
Unif. noise guid & 33,615 (1.014) & 106,463 (1.053) & 142,460 (1.080) & 264,263 (1.217) & 5.6\% \\
Unif. noise no guid & 34,353 (1.036) & 106,877 (1.057) & 148,555 (1.126) & 256,850 (1.183) & 38.1\% \\
\hline
\end{tabular}
\end{table}

\subsubsection{Faster and more accurate sampling} \label{App_A:curvature}

As noted by \cite{mini_traj_curv}, the curvature of learned generative trajectories is directly related to the truncation error of numerical ODE solvers: straighter trajectories require fewer integration steps to reach a given accuracy. \cite{bansal2026on} later formalized this link and introduced two acceleration-based straightness parameters, the average straightness ($\gamma_1$) and the piecewise straightness ($\gamma_{2,T}$).

Let $\{X_t\}_{t\in[0,1]}$ be a twice-differentiable flow governed by the ODE in Equation~\ref{eq:ode}, $\mathrm{d}X_t = u_t(X_t)\,\mathrm{d}t$, and let $\dot u_t(X_t) := \frac{\mathrm{d}}{\mathrm{d}t} u_t(X_t)$ denote its acceleration along the trajectory. For a uniform partition $t_i = i/T$, $i = 0,\dots,T$, the three metrics are
\begin{align*}
  S(X) &= \int_0^1 \mathbb{E}\big[\|X_1 - X_0 - u_t(X_t)\|_2^2\big]\,\mathrm{d}t, \\
  \gamma_1(X) &= \int_0^1 \mathbb{E}\big[\|\dot u_t(X_t)\|_2^2\big]\,\mathrm{d}t, \\
  \gamma_{2,T}(X) &= \max_{i\in[T]} \frac{1}{t_i - t_{i-1}} \int_{t_{i-1}}^{t_i} \mathbb{E}\big[\|\dot u_t(X_t)\|_2^2\big]\,\mathrm{d}t .
\end{align*}
In practice, we estimate $\gamma_1$ and $\gamma_{2,T}$ from finite differences of the learned velocity along the discretized trajectories, following Equation~7 of \cite{bansal2026on}. We integrate with Euler on the uniform grid $t_i = i/200$, so the step velocity
$v_i = (x_{i+1}-x_i)/\Delta t$ equals the learned field $u_{t_i}(x_{t_i})$, and the acceleration is the finite difference $a_i = (v_i - v_{i-1})/\Delta t$ at $t_1,\dots,t_{199}$. Expectations are taken over the 20 candidates of a sample (i.e.\ over the source noise). All quantities are in normalized die coordinates and divided by the number of movable coordinates of the sample (fixed blocks' sizes and preplaced blocks are pinned and contribute zero), so designs with different block counts are comparable. We report the median over the 100 test samples. To address the question of how many steps are actually needed, for each step count $n \in \{1, 10, 20, \dots, 100\}$ we re-integrate the same 20 candidates from the same source noise, so each $n$-step layout is paired with its own reference (for $n=200$). A sample meets a criterion at the smallest $n$ whose median over candidates satisfies it: RMS coordinate error $\le 0.01$ (1\% of the die), relative HPWL change $\le 0.5\%$, or overlap-fraction change $\le 0.5$ percentage points.

Crucially, our informed distribution improves all metrics compared to the uniform-source-distributed model (Table~\ref{tab:curvature_results}). The gains are large: $\gamma_1$ is 6--9$\times$ lower, $\gamma_{2,T}$ 4--5$\times$ lower, and $S$ 6--7$\times$ lower than for the matching uniform-noise model. Straighter trajectories also translate into cheaper sampling: informed models reach the reference accuracy in 1.6--1.7$\times$ fewer Euler steps for the RMS criterion (25--30 vs.\ 40--50), 1.7--2.5$\times$ fewer for HPWL (20--30 vs.\ 50), and 1.5--4$\times$ fewer for overlap (10--20 vs.\ 30--40). For a visual representation of the trajectory straightness, see Figure~\ref{fig:4_1_1_samp_70_center_traces}.

\begin{table}[htbp]
  \centering
  \caption{Trajectory straightness and sampling efficiency with informed vs. uniform source noise (medians over 100 FloorSet-Lite samples, 20 candidates each, normalized die units). Top: lower is straighter; $\gamma_{2,T}$ with $T = 200$. Bottom: Euler steps needed for the median candidate to match the 200-step reference (sweep grid $\{1, 10, \dots, 100\}$; non-multiples of 10 are medians between grid points).}
  \label{tab:curvature_results}
  \resizebox{\linewidth}{!}{%
  \begin{tabular}{lcccccc}
    \toprule
    & \multicolumn{3}{c}{Informed noise} & \multicolumn{3}{c}{Uniform noise} \\
    \cmidrule(lr){2-4} \cmidrule(lr){5-7}
    Metric & \texttt{flow1} & \texttt{flow2\_hpwl} & \texttt{flow3\_const} & \texttt{u\_flow1} & \texttt{u\_flow2\_hpwl} & \texttt{u\_flow3\_const} \\
    \midrule
    \multicolumn{7}{l}{\textit{Trajectory straightness}} \\
    Average straightness $\gamma_1$        & 0.638   & 0.738   & 0.731   & 3.882   & 5.436   & 6.466   \\
    Piecewise straightness $\gamma_{2,T}$  & 30.35   & 40.53   & 45.20   & 157.7   & 177.7   & 184.8   \\
    Straightness gap $S$                   & 0.00094 & 0.00088 & 0.00071 & 0.00596 & 0.00579 & 0.00495 \\
    \midrule
    \multicolumn{7}{l}{\textit{Euler steps to reach reference accuracy}} \\
    RMS error $\leq 0.01$          & 25 & 30 & 30 & 40 & 50 & 50 \\
    HPWL within 0.5\%              & 20 & 20 & 30 & 50 & 50 & 50 \\
    Overlap within 0.5\%           & 20 & 10 & 10 & 30 & 40 & 30 \\
    \bottomrule
  \end{tabular}%
  }
\end{table}

\subsection{Diversity Metric}\label{app_A:diversity}

\begin{figure}[htb]
  \centering
  \includegraphics[width=0.42\columnwidth]{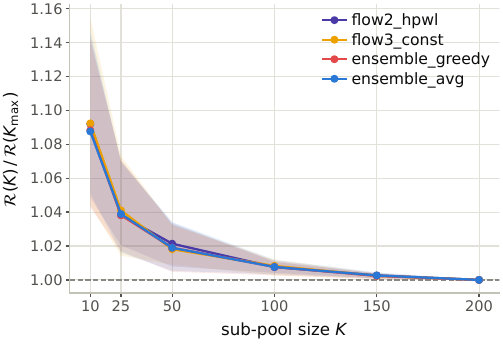}
  \caption{Convergence of the diversity ratio with pool size. For each of the 100 FloorSet-Lite test samples, $K$ layouts are drawn at random without replacement from the $K_{\max}=200$ generated layouts, and separately from the base-noise layouts. $\mathcal{H}_{\text{topo}}$ is averaged over 20 such draws to estimate the expected entropy of a random size-$K$ pool from these distributions, giving $\mathcal{R}(K) = \bar{\mathcal{H}}_\mathrm{gen}(K) / \bar{\mathcal{H}}_\mathrm{init}(K)$. At $K=K_{\max}$, there is a single draw, the full pool. Lines show the median over samples of $\mathcal{R}(K)/\mathcal{R}(K_{\max})$ and shaded bands its interquartile range.}
  \label{fig:k_convergence}
\end{figure}

Figure~\ref{fig:k_convergence} motivates the use of $K=200$ to perform the diversity study, showing that the ratio converged. Because $\mathcal{H}_{\text{topo}}$ is an entropy estimate, it is biased low for small pools, and more so for the noise than for the generated layouts. However, this bias follows a consistent pattern for all model variants: small pools overestimate the ratio by about 9\% at $K = 10$, but the bias falls below 1\% at $K = 100$ and to 0.3\% at $K = 150$. Thus, with $K = 200$ the ratios are effectively free of pool-size bias and comparable across models.

\begin{figure}[htb]
  \centering
  \includegraphics[width=\textwidth]{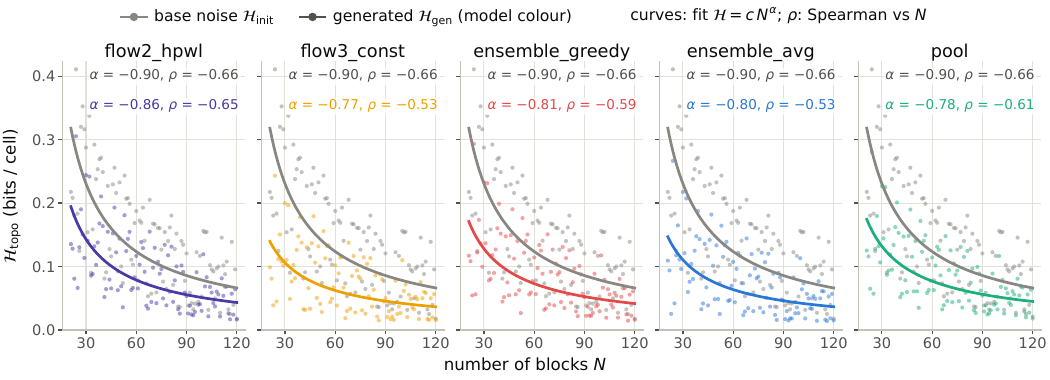}
  \caption{Topological entropy of the candidate pool vs.\ problem size in number of blocks $N$. Each point is one of the 100 FloorSet-Lite test samples ($N = 21$--$120$ blocks). For each sample, 200 candidates are generated from the same 200 base-noise layouts for every model. $\mathcal{H}_{\text{init}}$ (grey, identical in all panels) is measured on the noise layouts and $\mathcal{H}_{\text{gen}}$ (coloured) on the generated layouts, before legalization. \texttt{pool} splits the same budget of 200 candidates evenly among the four models (50 each, same noise). Curves are least-squares fits of $\log \mathcal{H} = \log c + \alpha \log N$; $\rho$ is the Spearman correlation between $\mathcal{H}$ and $N$. Both entropies fall roughly as $1/N$, so raw entropies are not comparable across samples with different numbers of blocks. We therefore compare models through the per-sample ratio
  $\mathcal{H}_{\text{gen}}/\mathcal{H}_{\text{init}}$.}
  \label{fig:h_vs_nblocks}
\end{figure}

Figure~\ref{fig:h_vs_nblocks} shows the dependence between $\mathcal{H}_{\text{topo}}$ and the floorplan's number of blocks $N$.
We fitted (least-squares) the $\mathcal{H}_\text{topo}$--$N$ curves with $\mathcal{H} = c N^\alpha$ and obtained exponents suggesting that the metric falls roughly as $1/N$: $\alpha = -0.77$ to $-0.86$ for $\mathcal{H}_{\text{gen}}$ across all model variants and $\alpha = -0.90$ for $\mathcal{H}_{\text{init}}$. Moreover, the Spearman correlation between $\mathcal{H}$ and $N$ shows a moderate negative correlation between the rank variables ($\approx -0.53$ to $-0.66$).

\subsection{Experiments on Classifier-Free Guidance} \label{app_A:CFG}
Classifier-Free Guidance is among the most popular methods for the guidance of generative models, being integrated into most state-of-the-art solutions for the generation of images, audio, and other data types. As explained in Appendix~\ref{app_B:background_flow_matching}, the idea is to train a conditional and an unconditional model simultaneously. Then, during sampling (see Equation~\ref{eq:cfg_velocity}), the steering direction $w (u_t^{\theta}(x|c) - u_t^{\theta}(x|\emptyset))$ is added to the model's outputs. The effect of this is pushing the generations towards the center of mass of the distribution, defining class-specific features and thus improving the fidelity of generations (see, for example, \cite{li2026towards} for an in-depth analysis).

\begin{figure}[t]
    \centering
    % Top image
    \includegraphics[width=0.7\linewidth]{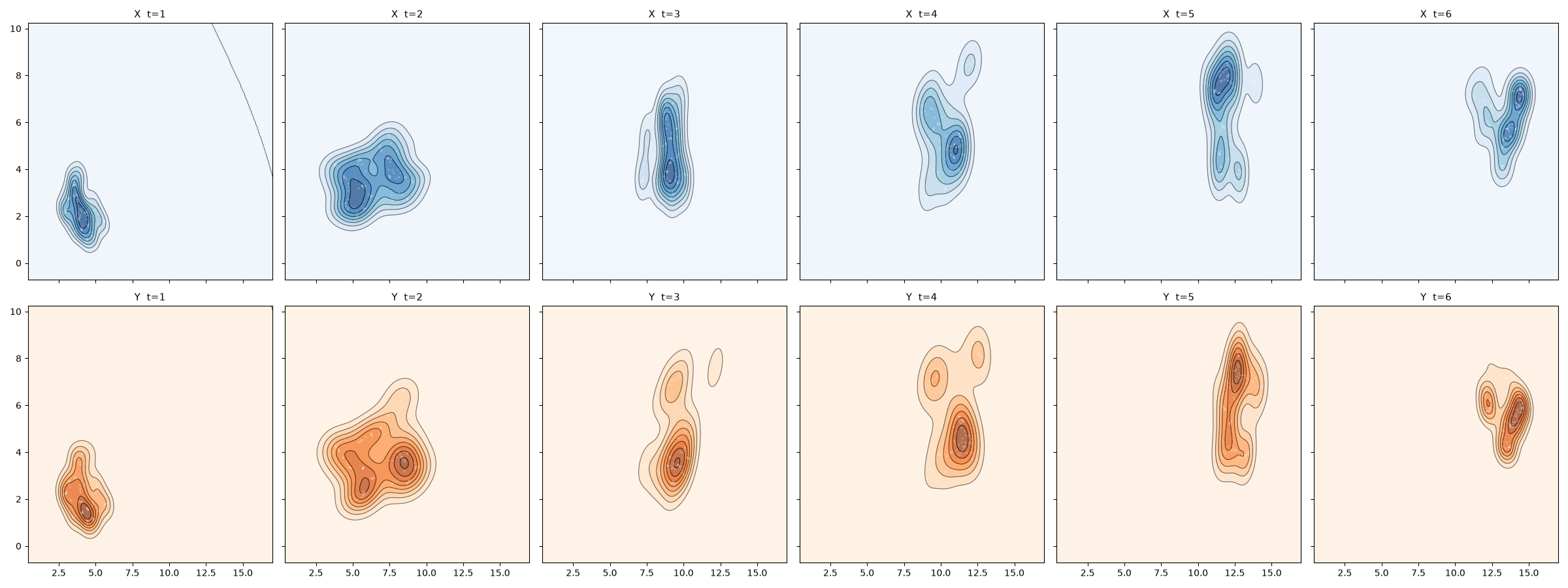}
    
    \vspace{0.5cm}
    
    % Bottom image
    \includegraphics[width=0.7\linewidth]{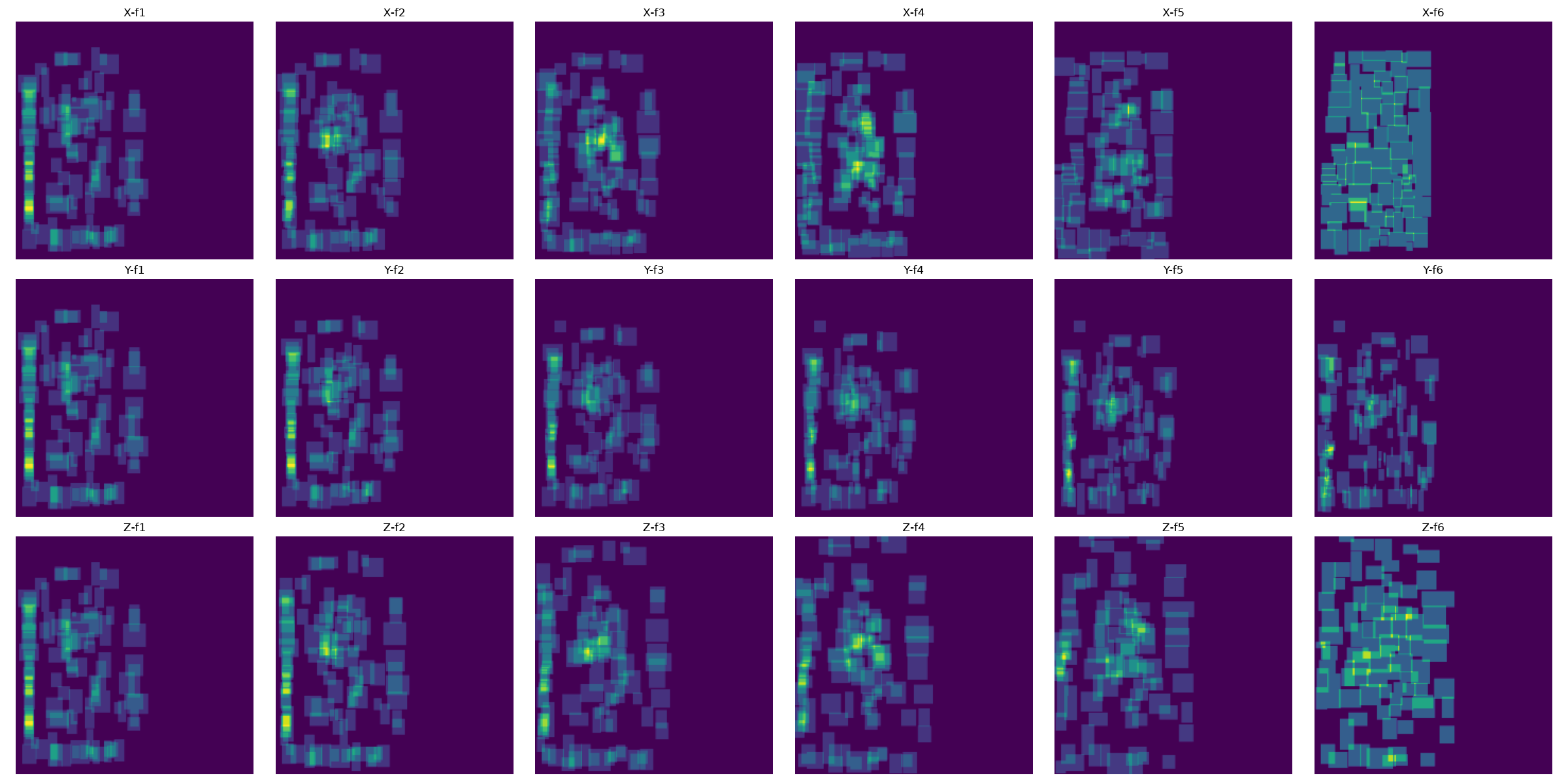}
    
    \caption{Comparison of the pushforward measure using the test dataset input constraints as guiding signals. Top: The first row shows the evolution of mass under the naive conditional model (without CFG), while the second shows the effect of the steering direction $\mathrm{cond} - \mathrm{uncond}$. Bottom: visualization of a single sample trajectory. The first row corresponds to the naive conditional model, the second to the unconditional, and the third to the steering direction $\mathrm{cond} - \mathrm{uncond}$.}
    \label{fig:push_forward}
\end{figure}

We tested CFG in our setting and, contrary to expectations, found that it degrades every metric relative to the vanilla conditional model ($w = 0$), with degradation growing with the guidance scale ($w = 0.5 \rightarrow 1.0 \rightarrow 2.0$). We hypothesize this happens because the unconditional model did not learn the average dataset statistics, given that the guiding signal (input constraints) is not independent of the initial distribution. The result of this is that the unconditional model generates non-legal floorplans that align with the constraints, but the steering direction $cond-uncond$ does not fulfill its goal of pushing the distribution towards class-specific centers of mass, creating artifacts instead. Figure~\ref{fig:push_forward} shows the pushforward measure (2D UMAP projection of the floorplan boundaries map) for the naive conditional model (using the test dataset input constraints as guiding signal), and the effect of the steering direction $\mathrm{cond} - \mathrm{uncond}$ (last row of each panel). Given this early evidence of the underperformance of CFG, the final FlowFloor version removed the conditioning dropout during training to save compute.

\subsection{Experiments on AutoGuidance} \label{app_A:AutoGuidance}
To further improve the quality of the generated candidates, we also explored another common technique for guiding the generation process, known as AutoGuidance. This method combines the base model with a lower-capacity model, following the formulation defined in Equation~\ref{eq:ag_velocity}.      

\begin{figure}[t]
    \centering
        \begin{subfigure}[b]{0.49\linewidth}
        \centering
        \includegraphics[width=\linewidth]{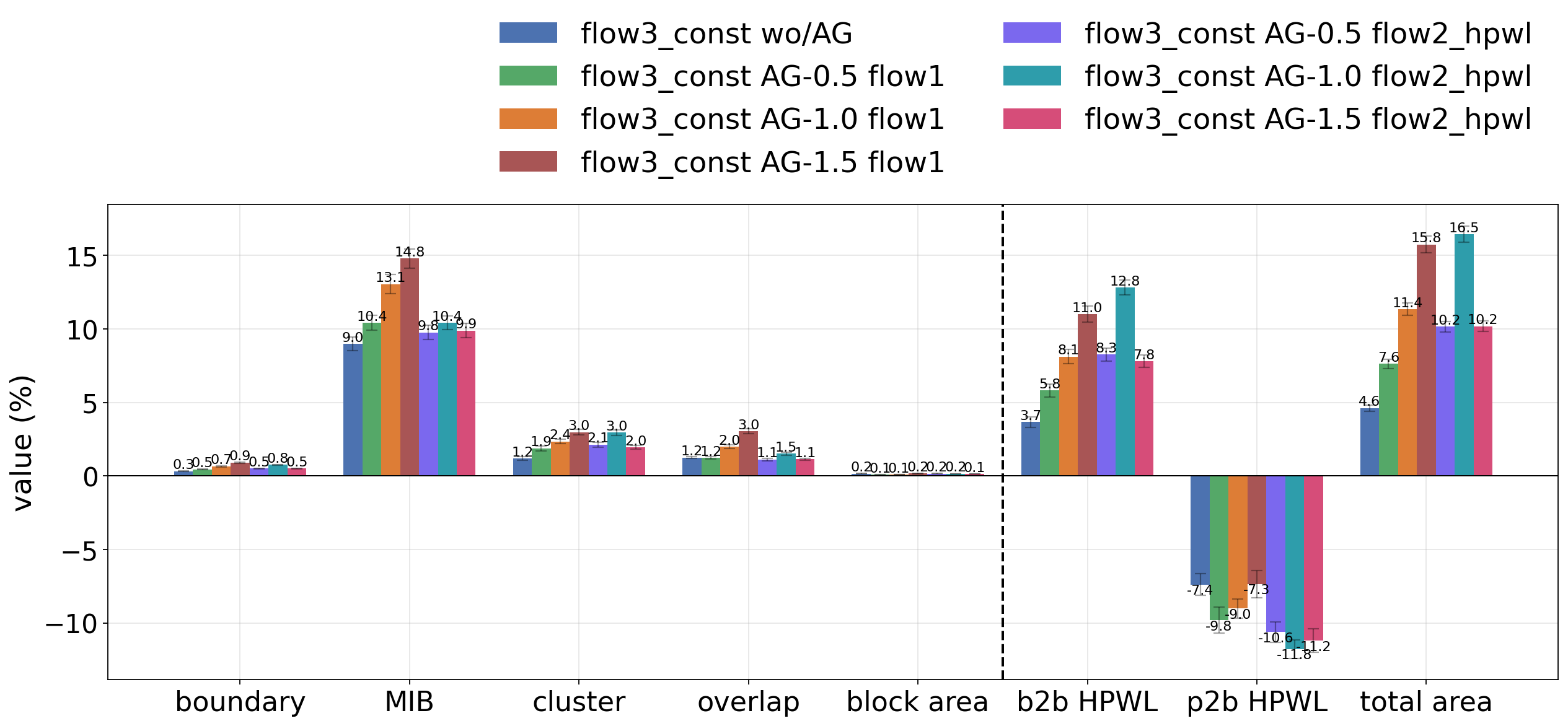}
        \label{fig:flow3_AG}
    \end{subfigure}\hfill
    \begin{subfigure}[b]{0.49\linewidth}
        \centering
        \includegraphics[width=\linewidth]{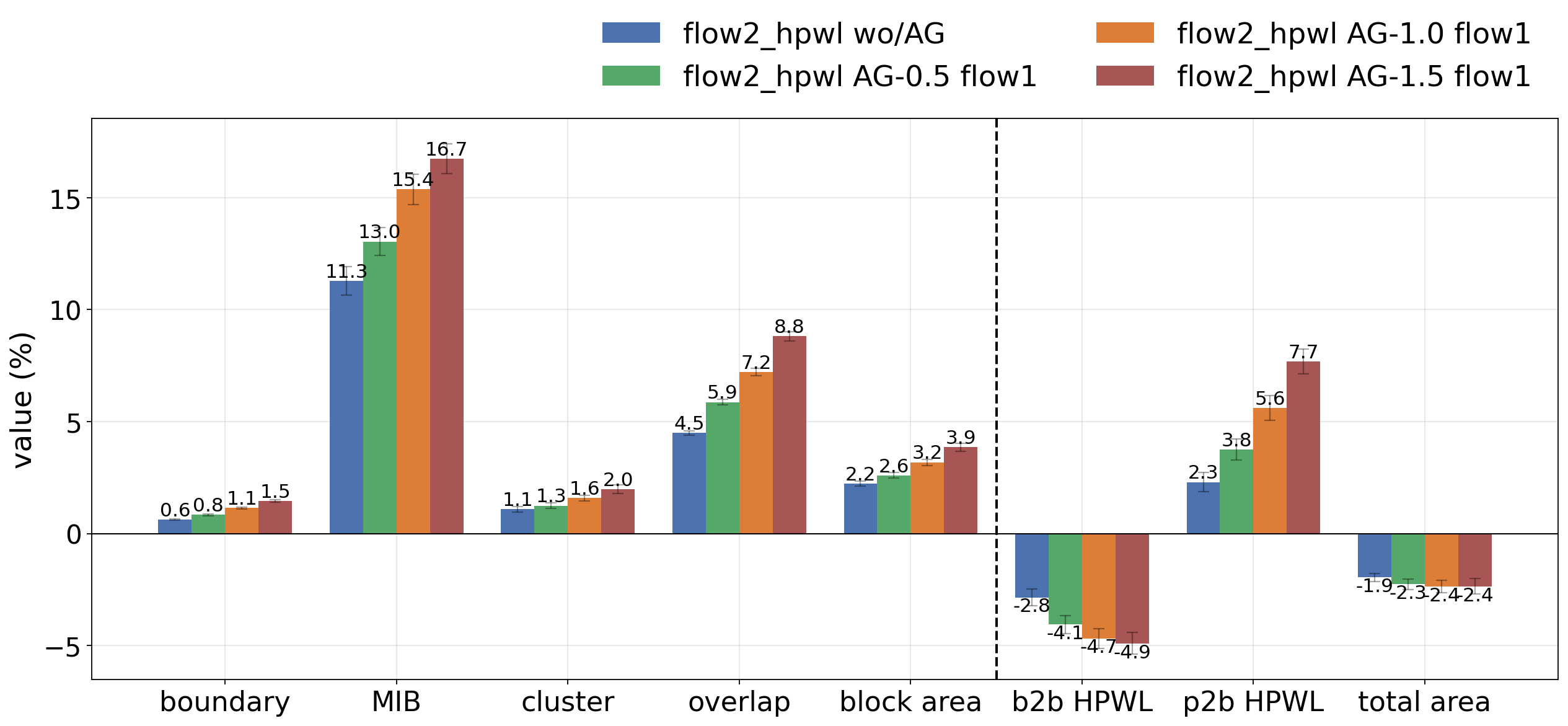}
        \label{fig:flow2_AG}
    \end{subfigure}
    \caption{Constraint and metric values obtained for the generated candidates (before legalization) under the different AutoGuidance combinations. Bars show results for the base models (\texttt{flow3\_const} and \texttt{flow2\_hpwl}) without guidance, compared against guidance with \texttt{flow2\_hpwl} and \texttt{flow1} as lower-capacity models, across guidance scales of 0.5, 1.0, and 1.5. Lower-capacity guidance consistently degrades performance relative to the unguided base models, with the strongest degradation observed when using \texttt{flow1} as the guiding model.}
    \label{fig:AG}
\end{figure}

We conducted several experiments using \texttt{flow3\_const} and \texttt{flow2\_hpwl} as base models, with guidance scales ranging from 0.5 to 1.5. Building on the curriculum learning strategy presented in the main paper, we used the different training stages as lower-capacity model versions. For \texttt{flow3\_const}, we evaluated AutoGuidance using \texttt{flow2\_hpwl} and \texttt{flow1} as the smaller models, with guidance scales of 0.5, 1.0, and 1.5. For \texttt{flow2\_hpwl}, we used only \texttt{flow1} as the smaller model, with the same guidance scale values. We analyze the results on the generated candidates before legalization. The resulting constraint and metric values for the different guidance combinations are shown in Figure \ref{fig:AG}.   
Overall, our results show that using lower-capacity models to guide the base model degrades the quality of the generated candidates. AutoGuidance does not yield any improvement in this setting. The combination of \texttt{flow3\_const} and \texttt{flow2\_hpwl} achieves the most stable results, with the least degradation relative to the base model without guidance. In contrast, using \texttt{flow1} as the low-capacity model for both \texttt{flow3\_const} and \texttt{flow2\_hpwl} consistently degrades performance, with degradation increasing as the guidance scale increases. Our main hypothesis is that using models trained with different loss formulations is not well-suited for AutoGuidance in this setting. This would also explain the particularly poor performance observed with \texttt{flow1}, which is trained using only the flow matching loss, without any constraint loss. As a result, pushing the base model away from \texttt{flow1}'s velocity field over-amplifies the difference between the two objectives, driving the generated candidates into an out-of-distribution region of the candidate space.

\subsection{Media Supplement} \label{app_A:media}

\begin{figure}[t]
    \centering
    \includegraphics[width=0.8\textwidth]{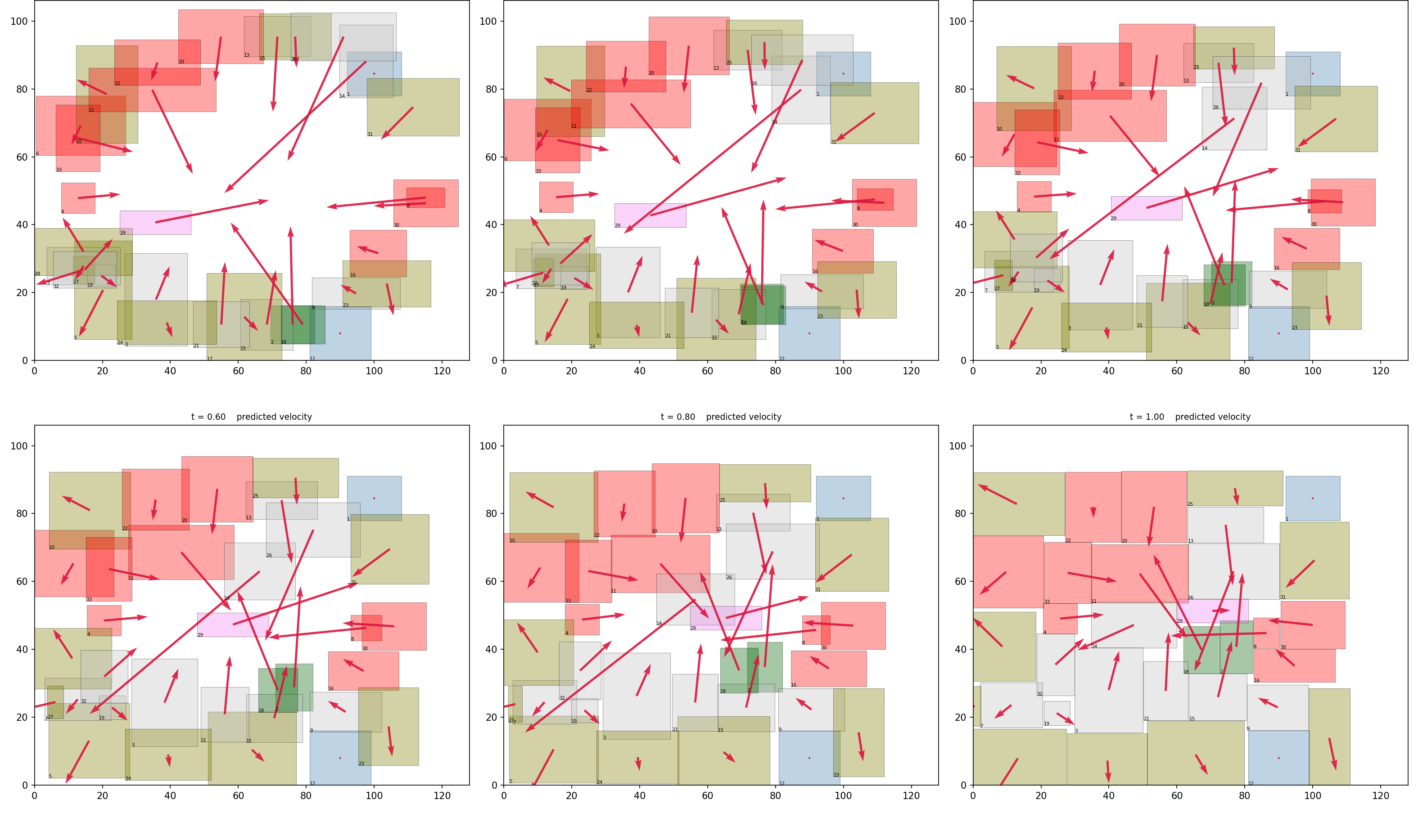}
    \caption{Quiver plot of velocities predicted by FlowFloor for each block center at timesteps $t=0,0.2, \ldots,0.8,1$. Notice how the initial point is largely determined by the p2b connectivity and boundary constraints. This motivated the use of the average of three uniform distributions to put more probability mass in the center for free blocks. See the informed initial distribution design in Appendix~\ref{app_B:initial_dist_design}.}
    \label{fig:4_1_1_samp_12_quiver}
\end{figure}

\begin{figure}[t]
    \centering
    \includegraphics[width=0.5\textwidth]{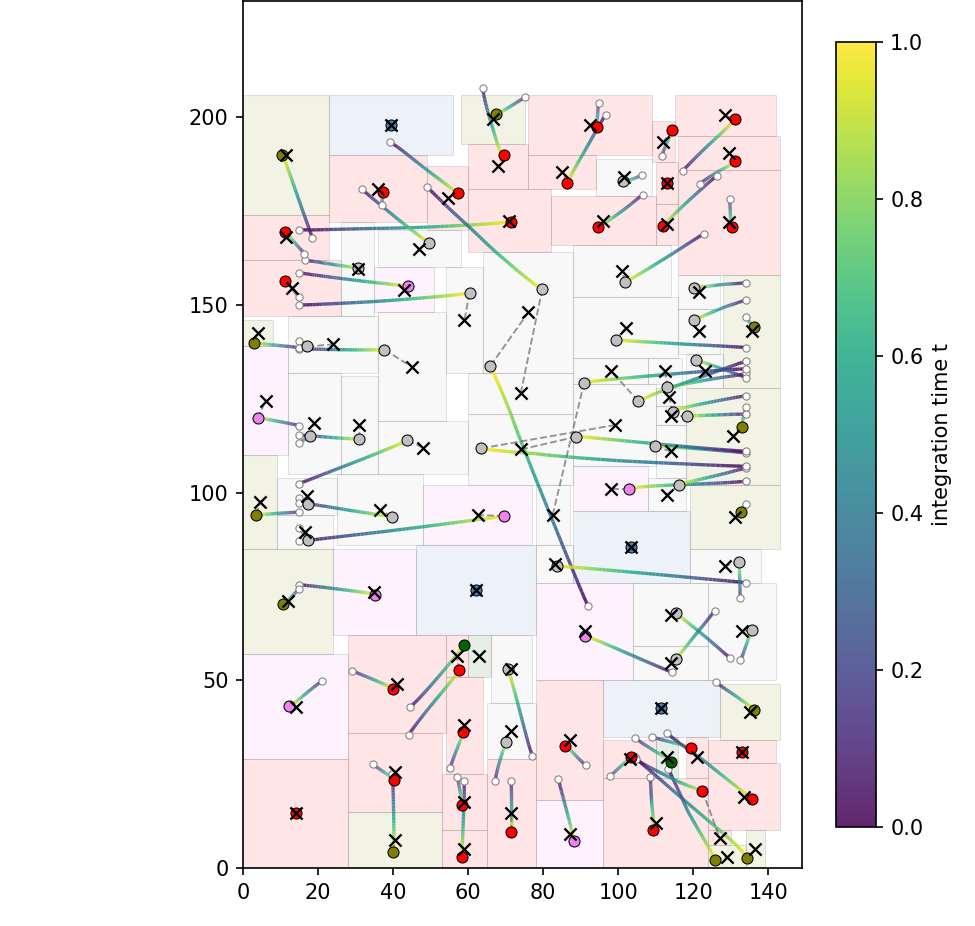}
    \caption{Center trajectories produced by FlowFloor at inference time. The reference solution is shown in the background with muted colors. White dots represent the random positions of the centers at time $t=0$, and the colored dot is the final position of the center at time $t=1$ (the color of the dot matches that of the corresponding reference block). The dashed line connects the predicted centers with the reference ones. Observe the straightness of the center trajectories during sampling: this is crucial for both our curriculum learning strategy and for fast and accurate sampling.}
    \label{fig:4_1_1_samp_70_center_traces}
\end{figure}

Figures~\ref{fig:4_1_1_samp_12_quiver} and \ref{fig:4_1_1_samp_70_center_traces} highlight key structural characteristics of FlowFloor. As shown in Figure~\ref{fig:4_1_1_samp_12_quiver}, the initial distribution at time $t=0$ is largely determined by the boundary and p2b connectivity, combined with the cluster push toward the anchor point. Furthermore, Figure~\ref{fig:4_1_1_samp_70_center_traces} shows how our model learns linear trajectories from noise to data to minimize the kinetic energy of the flow. This linearity is crucial: it enables reliable one-shot predictions during training, allowing us to directly optimize final metrics such as HPWL at $t=1$, and facilitates fast inference with very few ODE simulation steps. See Appendix~\ref{app_A:benefits_init_dist} for a deeper analysis of trajectory straightness.

%-------------------------------------------------------------------------------------------------------------------------------

\subsection{Comparison with an analytical floorplanner}
\label{sec:comparison_floorset}

\begin{table}[!b]
\centering
\caption{Comparison on the reported samples by~\cite{huang2026toward} on a subset of FloorSet-Lite. HPWL refers to total HPWL (b2b plus p2b) and Area refers to the bounding-box area of the legalized floorplan, both in FloorSet units. Huang et al. report the best of 100 parallel trials; we report our expected best of 100 and the best of all 200 candidates. The Ratio row is the mean over the samples of each value divided by Ours (best of 200)'s. In each row and metric, the lowest value is in bold and the second lowest is underlined, ground truth included.}
\label{tab:comparison_floorset_lite}
\begin{tabular}{l cc cc cc cc}
\toprule
\multirow{2}{*}[-0.3em]{\textbf{Benchmark}} & \multicolumn{2}{c}{Ground truth (FloorSet)} & \multicolumn{2}{c}{\cite{huang2026toward}} & \multicolumn{2}{c}{Ours (best of 100)$^\ast$} & \multicolumn{2}{c}{Ours (best of 200)} \\
\cmidrule(lr){2-3} \cmidrule(lr){4-5} \cmidrule(lr){6-7} \cmidrule(lr){8-9}
 & HPWL & Area & HPWL & Area & HPWL & Area & HPWL & Area \\
\midrule
intel\_lite21 & 4.22 & \textbf{6955} & 4.43 & 6988.60 & \underline{4.14} & \underline{6986.05} & \textbf{4.13} & 6986.88 \\
intel\_lite30 & \textbf{17.86} & 9880 & \underline{18.17} & 9961.12 & 18.34 & \textbf{9745.32} & 18.41 & \underline{9752.60} \\
intel\_lite40 & \underline{17.97} & 12650 & \textbf{17.37} & 12739.58 & 18.12 & \underline{12577.74} & 18.08 & \textbf{12521.79} \\
intel\_lite50 & \underline{18.95} & 19710 & \textbf{18.48} & 19945.92 & 19.08 & \underline{19611.58} & 19.06 & \textbf{19585.25} \\
intel\_lite60 & \textbf{94.90} & 17584 & \underline{95.25} & 17435.39 & 97.37 & \underline{17279.25} & 98.28 & \textbf{17141.71} \\
intel\_lite70 & \textbf{71.98} & \textbf{22218} & 74.18 & \underline{22617.82} & 74.04 & 22637.94 & \underline{73.49} & 22731.07 \\
intel\_lite80 & \textbf{407.96} & 24957 & 425.77 & \underline{24905.64} & 420.33 & 25045.73 & \underline{419.91} & \textbf{24823.60} \\
intel\_lite90 & \textbf{246.75} & \textbf{28684} & 255.19 & 28792.09 & 251.11 & \underline{28704.55} & \underline{249.46} & \textbf{28684.00} \\
intel\_lite100 & \textbf{104.69} & \textbf{29394} & \underline{104.89} & 31674.44 & 114.01 & 30493.76 & 114.42 & \underline{30421.29} \\
intel\_lite110 & 295.21 & 30316 & 306.42 & 30209.92 & \underline{294.10} & \underline{30123.82} & \textbf{293.90} & \textbf{30104.00} \\
intel\_lite120 & \textbf{1357.00} & \underline{34715} & 1418.14 & \textbf{34628.26} & 1366.45 & 34910.72 & \underline{1362.45} & 34847.81 \\
\midrule
\textbf{Ratio} & \textbf{0.98} & \textbf{1.00} & \underline{1.00} & \underline{1.01} & \underline{1.00} & \textbf{1.00} & \underline{1.00} & \textbf{1.00} \\
\bottomrule
\end{tabular}
\begin{flushleft}
\footnotesize
$^\ast$Expected best of 100: mean over 500 random 100-candidate subsets of the 200, with candidate selection re-run inside each subset.
\end{flushleft}
\end{table}

We compare our results with those of~\cite{huang2026toward}, the most recent analytical floorplanner, which chains three optimization stages: a semidefinite-programming initialization, an augmented-Lagrangian global floorplanning stage that handles the constraints, and a second-order-cone legalization that also minimizes area. It is the only method we are aware of that reports results on FloorSet-Lite. They evaluate on 11 test designs, intel\_lite21 to intel\_lite120, which are designs 0, 9, 19, \dots, 99 of the 100-design test set we use throughout. Huang et al.\ report the best of 100 parallel trials, so we estimate our matching budget as the mean over 500 random 100-candidate subsets of our 200-candidate pool, with candidate selection re-run within each subset. Table~\ref{tab:comparison_floorset_lite} lists all their results alongside our two budgets. We also report all of our per-sample results in Table~\ref{tab:per_design_floorset}, to facilitate similar comparisons in future work.

Both methods stay close to the reference: averaged over the 11 designs, Huang et al.\ are 1.9\% above reference HPWL and 1.0\% above reference area, compared with 2.0\% / 0.2\% for our best-of-100 and 1.9\% / 0.0\% for our best-of-200. Per sample, our best-of-200 achieves lower HPWL on 6/11 designs (notably 3.9\% lower on \texttt{intel\_lite120}) and smaller area on 9/11 (6/11 and 8/11 for best-of-100).

Three caveats of the comparison are worth mentioning when reading Table~\ref{tab:comparison_floorset_lite}. The first is that our legalizer uses the 1\% area tolerance granted by the rules of Intel's ICCAD 2026 CAD Contest on FloorSet~\cite{iccad2026_probc_floorset}: a soft block may be up to 1\% smaller than its target area. Huang et al.\ instead require every soft block to reach at least its target area. Secondly, Huang et al.\ report zero constraint violations on all 11 designs. Our legalized floorplans have no hard-constraint violations, but they keep small residual violations of the soft constraints. Finally, the 11 designs are a sample of the 100 test designs FloorSet offers, and not a favorable one for us: our mean HPWL gap to the reference is 1.9\% on these 11 but 0.8\% over all 100 designs (area is 0.0\% vs. 0.1\%). 

With these caveats, our learned generator followed by legalization matches the quality of the most recent analytical method on FloorSet-Lite. Both are level on HPWL, within 2\% of the near-optimal reference. Our area is smaller, partly because of the 1\% block-area margin, at the cost of small residual soft constraint violations that Huang et al.\ avoid.

{\setlength{\tabcolsep}{4pt}
\renewcommand{\arraystretch}{0.88}
\begin{longtable}{rrrrrrrrrrrrrr}
\caption{Per-design post-legalization results on the FloorSet-Lite test set: for each of the 100 designs, we show the best legalized candidate out of 200 according to our rank formula (see Appendix~\ref{app_A:candidate_selection}). \emph{Blocks} is the design's block count. Violation columns are constraint violation magnitudes as a percentage of the design (0 means satisfied): boundary (Bnd.), multi-instantiation blocks (MIB), cluster (Clu.), and block area (Blk.\ area). Block area is the only hard constraint out of the four, but stays within the 1\% margin specified by Intel in the ICCAD competition~\cite{iccad2026_probc_floorset}. Overlap is 0.00\% in every design, so it is not shown. For HPWL and area, \emph{abs.}\ is the kept floorplan's value in FloorSet units and $\Delta$\% its signed gap to the FloorSet reference floorplan (negative is better than the reference). $^\dagger$The p2b gap is left out (--) for the 11 designs whose p2b nets carry less than 0.5\% of the reference wirelength, where the normalized percentage is uninformative; its mean is over the remaining 89.}
\label{tab:per_design_floorset} \\
\toprule
& & \multicolumn{4}{c}{Violation (\%) $\downarrow$} & \multicolumn{2}{c}{b2b HPWL} & \multicolumn{2}{c}{p2b HPWL$^\dagger$} & \multicolumn{2}{c}{Total HPWL} & \multicolumn{2}{c}{Total area} \\
\cmidrule(lr){3-6} \cmidrule(lr){7-8} \cmidrule(lr){9-10} \cmidrule(lr){11-12} \cmidrule(lr){13-14}
Design & Blocks & Bnd. & MIB & Clu. & Blk.\ area & abs. & $\Delta$\% & abs. & $\Delta$\% & abs. & $\Delta$\% & abs. & $\Delta$\% \\
\midrule
\endfirsthead
\multicolumn{14}{l}{\tablename\ \thetable{} -- continued} \\
\toprule
& & \multicolumn{4}{c}{Violation (\%) $\downarrow$} & \multicolumn{2}{c}{b2b HPWL} & \multicolumn{2}{c}{p2b HPWL$^\dagger$} & \multicolumn{2}{c}{Total HPWL} & \multicolumn{2}{c}{Total area} \\
\cmidrule(lr){3-6} \cmidrule(lr){7-8} \cmidrule(lr){9-10} \cmidrule(lr){11-12} \cmidrule(lr){13-14}
Design & Blocks & Bnd. & MIB & Clu. & Blk.\ area & abs. & $\Delta$\% & abs. & $\Delta$\% & abs. & $\Delta$\% & abs. & $\Delta$\% \\
\midrule
\endhead
\midrule
\multicolumn{14}{r}{continued on next page} \\
\endfoot
\bottomrule
\endlastfoot
0 & 21 & 0.00 & 0.00 & 0.18 & 0.30 & 3.17 & $-$2.81 & 0.96 & 0.00 & 4.13 & $-$2.29 & 6987 & 0.46 \\
1 & 22 & 0.00 & 0.00 & 0.00 & 0.58 & 2.25 & 1.22 & 1.98 & 0.00 & 4.22 & 0.52 & 9671 & 0.34 \\
2 & 23 & 0.04 & 0.00 & 0.00 & 0.69 & 4.79 & $-$3.22 & 2.36 & 0.00 & 7.15 & $-$2.29 & 9145 & 0.74 \\
3 & 24 & 0.20 & 0.80 & 0.00 & 0.88 & 2.39 & $-$11.37 & 0.01 & -- & 2.40 & $-$11.34 & 8346 & $-$0.38 \\
4 & 25 & 0.00 & 0.00 & 0.00 & 0.79 & 8.90 & $-$1.38 & 1.26 & 0.00 & 10.16 & $-$1.13 & 7103 & $-$2.74 \\
5 & 26 & 0.00 & 0.00 & 1.36 & 0.69 & 5.60 & 0.74 & 2.56 & $-$0.62 & 8.16 & 0.31 & 8051 & $-$0.60 \\
6 & 27 & 0.00 & 0.00 & 0.14 & 0.88 & 9.70 & 1.96 & 0.27 & 0.00 & 9.97 & 1.83 & 6653 & $-$0.32 \\
7 & 28 & 0.22 & 0.00 & 0.12 & 0.59 & 32.88 & $-$1.70 & 0.03 & -- & 32.91 & $-$1.66 & 10380 & $-$0.19 \\
8 & 29 & 0.00 & 0.00 & 0.00 & 0.79 & 13.46 & $-$0.22 & 0.43 & 0.00 & 13.88 & $-$0.27 & 8679 & $-$0.65 \\
9 & 30 & 0.00 & 1.33 & 0.00 & 0.80 & 17.95 & 3.21 & 0.46 & 0.00 & 18.41 & 3.07 & 9753 & $-$1.29 \\
10 & 31 & 0.00 & 0.00 & 0.00 & 0.79 & 4.39 & $-$10.85 & 4.12 & 0.27 & 8.51 & $-$5.79 & 9476 & 0.98 \\
11 & 32 & 0.07 & 0.00 & 0.00 & 0.74 & 8.27 & $-$0.99 & 0.03 & -- & 8.30 & $-$0.87 & 9705 & 0.24 \\
12 & 33 & 0.09 & 0.00 & 0.00 & 0.64 & 6.36 & $-$7.03 & 6.16 & $-$0.41 & 12.52 & $-$3.89 & 10006 & $-$0.04 \\
13 & 34 & 0.00 & 0.00 & 0.00 & 0.81 & 11.60 & $-$4.88 & 2.28 & 3.50 & 13.89 & $-$3.59 & 9431 & $-$1.76 \\
14 & 35 & 0.04 & 0.00 & 0.00 & 0.83 & 18.94 & 0.25 & 0.58 & 0.00 & 19.52 & 0.27 & 8178 & $-$1.02 \\
15 & 36 & 0.00 & 0.00 & 0.00 & 0.88 & 23.93 & $-$1.46 & 0.69 & 0.00 & 24.62 & $-$1.39 & 10614 & $-$1.83 \\
16 & 37 & 0.00 & 0.13 & 0.00 & 0.61 & 25.16 & $-$0.76 & 0.48 & 0.00 & 25.64 & $-$0.73 & 11443 & $-$0.87 \\
17 & 38 & 0.00 & 0.00 & 0.00 & 0.83 & 9.79 & $-$2.95 & 0.76 & 0.00 & 10.56 & $-$2.80 & 15978 & 0.67 \\
18 & 39 & 0.10 & 0.00 & 0.00 & 0.62 & 8.47 & $-$0.81 & 0.84 & 0.00 & 9.31 & $-$0.73 & 11718 & 1.90 \\
19 & 40 & 0.00 & 0.00 & 0.00 & 0.74 & 17.44 & 0.59 & 0.65 & 0.00 & 18.08 & 0.61 & 12522 & $-$1.01 \\
20 & 41 & 0.00 & 0.00 & 0.00 & 0.82 & 8.91 & $-$1.88 & 7.71 & 0.00 & 16.62 & $-$1.05 & 11989 & 1.34 \\
21 & 42 & 0.02 & 0.00 & 0.00 & 0.59 & 11.87 & $-$3.05 & 6.38 & $-$0.46 & 18.26 & $-$2.16 & 13446 & 1.99 \\
22 & 43 & 0.00 & 0.00 & 0.00 & 0.60 & 23.47 & 1.40 & 0.85 & $-$6.51 & 24.32 & 1.10 & 13702 & $-$0.73 \\
23 & 44 & 0.03 & 1.03 & 0.00 & 0.83 & 84.94 & $-$1.94 & 5.87 & 3.23 & 90.82 & $-$1.62 & 11500 & $-$0.28 \\
24 & 45 & 0.00 & 0.00 & 0.60 & 0.84 & 19.43 & $-$1.37 & 4.77 & 1.88 & 24.20 & $-$0.75 & 13242 & $-$1.78 \\
25 & 46 & 0.17 & 0.00 & 0.00 & 0.77 & 44.47 & 1.10 & 1.59 & 2.92 & 46.06 & 1.16 & 13094 & 1.79 \\
26 & 47 & 0.00 & 0.00 & 0.00 & 0.75 & 26.23 & 2.85 & 1.21 & $-$2.85 & 27.44 & 2.58 & 18099 & 0.06 \\
27 & 48 & 0.00 & 0.00 & 0.04 & 0.65 & 28.29 & 0.87 & 1.03 & 0.00 & 29.32 & 0.84 & 16134 & 1.63 \\
28 & 49 & 0.00 & 7.01 & 0.00 & 0.73 & 12.31 & $-$2.23 & 8.34 & $-$1.63 & 20.64 & $-$1.99 & 15690 & 0.94 \\
29 & 50 & 0.00 & 0.00 & 0.31 & 0.87 & 17.91 & 0.49 & 1.16 & 2.03 & 19.06 & 0.58 & 19585 & $-$0.63 \\
30 & 51 & 0.03 & 0.00 & 0.00 & 0.77 & 60.31 & 0.96 & 9.47 & 0.65 & 69.78 & 0.92 & 18269 & $-$0.10 \\
31 & 52 & 0.05 & 0.37 & 0.00 & 0.84 & 57.55 & 0.54 & 13.08 & $-$0.21 & 70.63 & 0.40 & 16951 & $-$1.86 \\
32 & 53 & 0.00 & 0.00 & 0.00 & 0.72 & 36.53 & 2.91 & 0.11 & -- & 36.64 & 2.94 & 16265 & 0.40 \\
33 & 54 & 0.09 & 0.00 & 0.00 & 0.57 & 34.91 & 0.35 & 2.03 & 3.48 & 36.94 & 0.51 & 18301 & 2.13 \\
34 & 55 & 0.01 & 0.00 & 0.49 & 0.61 & 24.45 & 1.75 & 2.57 & 1.46 & 27.02 & 1.72 & 16363 & $-$0.32 \\
35 & 56 & 0.00 & 0.00 & 0.00 & 0.67 & 20.62 & 3.90 & 1.82 & $-$0.56 & 22.44 & 3.52 & 17550 & 1.74 \\
36 & 57 & 0.00 & 0.00 & 0.00 & 0.84 & 38.89 & 0.98 & 10.34 & 0.00 & 49.23 & 0.76 & 19325 & $-$0.74 \\
37 & 58 & 0.00 & 0.00 & 0.00 & 0.85 & 43.53 & $-$0.62 & 11.51 & 1.04 & 55.04 & $-$0.28 & 16580 & $-$1.06 \\
38 & 59 & 0.00 & 0.00 & 0.72 & 0.70 & 75.49 & 1.93 & 2.66 & 0.54 & 78.15 & 1.88 & 17565 & $-$1.10 \\
39 & 60 & 0.00 & 0.00 & 0.00 & 0.88 & 95.55 & 3.66 & 2.73 & 0.00 & 98.28 & 3.56 & 17142 & $-$2.52 \\
40 & 61 & 0.00 & 0.00 & 0.00 & 0.72 & 27.12 & $-$2.14 & 15.87 & 0.47 & 43.00 & $-$1.19 & 19219 & $-$0.87 \\
41 & 62 & 0.00 & 0.00 & 0.00 & 0.89 & 49.69 & 1.60 & 3.26 & 1.18 & 52.95 & 1.58 & 21536 & 0.15 \\
42 & 63 & 0.00 & 0.00 & 1.07 & 0.85 & 21.88 & $-$2.36 & 3.00 & 2.76 & 24.88 & $-$1.77 & 17779 & $-$0.43 \\
43 & 64 & 0.03 & 0.00 & 0.00 & 0.84 & 64.44 & 4.85 & 2.04 & 4.72 & 66.48 & 4.85 & 20197 & $-$1.66 \\
44 & 65 & 0.00 & 0.00 & 0.00 & 0.81 & 108.59 & 4.11 & 4.42 & $-$1.49 & 113.01 & 3.88 & 19374 & 0.16 \\
45 & 66 & 0.00 & 0.00 & 0.00 & 0.70 & 65.89 & $-$1.16 & 13.67 & 0.20 & 79.56 & $-$0.93 & 20378 & 0.14 \\
46 & 67 & 0.00 & 0.00 & 0.23 & 0.70 & 29.43 & $-$2.41 & 27.96 & 0.18 & 57.39 & $-$1.17 & 23081 & 0.11 \\
47 & 68 & 0.18 & 0.00 & 0.60 & 0.85 & 43.75 & 3.78 & 0.17 & -- & 43.92 & 3.75 & 23183 & $-$0.81 \\
48 & 69 & 0.02 & 0.00 & 0.00 & 0.61 & 68.97 & $-$1.36 & 24.20 & $-$0.06 & 93.17 & $-$1.02 & 24288 & 1.80 \\
49 & 70 & 0.06 & 0.00 & 0.19 & 0.69 & 70.68 & 2.10 & 2.82 & 2.12 & 73.49 & 2.10 & 22731 & 2.31 \\
50 & 71 & 0.00 & 0.00 & 0.00 & 0.74 & 29.86 & 1.38 & 2.28 & 1.13 & 32.13 & 1.36 & 19852 & 0.45 \\
51 & 72 & 0.01 & 0.00 & 0.00 & 0.68 & 41.15 & $-$1.01 & 33.55 & $-$0.88 & 74.70 & $-$0.95 & 23828 & 0.59 \\
52 & 73 & 0.04 & 0.00 & 0.00 & 0.68 & 73.28 & 5.49 & 2.81 & 2.99 & 76.09 & 5.39 & 19466 & 1.18 \\
53 & 74 & 0.04 & 0.00 & 0.00 & 0.72 & 158.95 & 1.74 & 4.09 & 1.80 & 163.04 & 1.74 & 24500 & 0.44 \\
54 & 75 & 0.06 & 0.77 & 0.15 & 0.59 & 41.33 & 2.13 & 6.78 & 0.24 & 48.12 & 1.86 & 26995 & 1.84 \\
55 & 76 & 0.30 & 0.00 & 0.06 & 0.77 & 140.26 & $-$0.59 & 19.12 & 1.90 & 159.38 & $-$0.30 & 23217 & $-$2.00 \\
56 & 77 & 0.00 & 0.00 & 0.00 & 0.76 & 46.81 & 4.18 & 2.91 & 2.71 & 49.72 & 4.09 & 26538 & 1.20 \\
57 & 78 & 0.00 & 0.00 & 0.00 & 0.82 & 158.54 & 0.23 & 28.56 & 1.21 & 187.10 & 0.38 & 24528 & 0.00 \\
58 & 79 & 0.00 & 0.00 & 0.00 & 0.74 & 53.88 & 6.60 & 5.22 & 0.37 & 59.10 & 6.01 & 24310 & 2.02 \\
59 & 80 & 0.00 & 2.86 & 0.00 & 0.85 & 417.29 & 2.94 & 2.62 & 1.53 & 419.91 & 2.93 & 24824 & $-$0.53 \\
60 & 81 & 0.00 & 0.75 & 0.00 & 0.79 & 100.42 & 7.99 & 0.20 & -- & 100.62 & 8.04 & 23188 & 1.03 \\
61 & 82 & 0.16 & 0.00 & 0.01 & 0.62 & 41.00 & 0.44 & 25.21 & $-$1.76 & 66.21 & $-$0.41 & 22490 & 1.86 \\
62 & 83 & 0.00 & 0.00 & 0.00 & 0.70 & 193.14 & 1.70 & 4.76 & 3.55 & 197.90 & 1.75 & 24819 & 0.83 \\
63 & 84 & 0.04 & 0.00 & 1.33 & 0.72 & 111.69 & 2.61 & 3.58 & 0.87 & 115.27 & 2.56 & 26032 & 0.43 \\
64 & 85 & 0.01 & 0.00 & 0.00 & 0.72 & 98.16 & $-$1.52 & 43.70 & 0.48 & 141.87 & $-$0.91 & 27741 & 1.42 \\
65 & 86 & 0.00 & 0.00 & 0.42 & 0.78 & 61.74 & $-$2.63 & 35.21 & 0.80 & 96.96 & $-$1.41 & 28080 & $-$0.69 \\
66 & 87 & 0.00 & 0.00 & 0.00 & 0.63 & 80.10 & 4.00 & 3.57 & 2.96 & 83.67 & 3.96 & 28707 & 1.29 \\
67 & 88 & 0.00 & 0.00 & 0.00 & 0.75 & 52.45 & $-$0.16 & 6.32 & 3.71 & 58.77 & 0.24 & 27719 & $-$0.33 \\
68 & 89 & 0.01 & 0.00 & 0.00 & 0.78 & 72.64 & $-$2.20 & 26.19 & 0.38 & 98.83 & $-$1.53 & 28486 & $-$0.26 \\
69 & 90 & 0.06 & 2.20 & 0.00 & 0.74 & 243.53 & 1.08 & 5.93 & 1.71 & 249.46 & 1.10 & 28684 & 0.00 \\
70 & 91 & 0.02 & 0.00 & 0.08 & 0.58 & 73.74 & $-$1.59 & 37.14 & 0.46 & 110.88 & $-$0.91 & 29713 & 0.87 \\
71 & 92 & 0.00 & 0.89 & 0.00 & 0.91 & 252.83 & 1.72 & 36.86 & 0.26 & 289.69 & 1.53 & 28846 & $-$1.70 \\
72 & 93 & 0.00 & 0.00 & 0.00 & 0.87 & 267.98 & 0.39 & 49.40 & 0.30 & 317.38 & 0.38 & 31279 & $-$1.91 \\
73 & 94 & 0.00 & 0.00 & 0.00 & 0.85 & 257.99 & $-$0.95 & 55.35 & 1.45 & 313.34 & $-$0.53 & 27704 & $-$1.59 \\
74 & 95 & 0.01 & 0.00 & 1.89 & 0.77 & 64.18 & 1.61 & 36.87 & $-$3.39 & 101.05 & $-$0.27 & 30191 & 1.87 \\
75 & 96 & 0.08 & 0.00 & 0.23 & 0.78 & 105.52 & 3.61 & 6.71 & 0.99 & 112.23 & 3.45 & 28946 & 3.27 \\
76 & 97 & 0.02 & 0.00 & 0.13 & 0.48 & 99.58 & 0.02 & 49.37 & $-$0.28 & 148.95 & $-$0.08 & 29402 & 1.90 \\
77 & 98 & 0.04 & 0.00 & 0.00 & 0.77 & 658.87 & $-$0.36 & 7.53 & 2.80 & 666.41 & $-$0.33 & 28575 & $-$0.66 \\
78 & 99 & 0.04 & 0.00 & 0.00 & 0.90 & 786.50 & 0.84 & 42.25 & 0.00 & 828.75 & 0.80 & 30001 & $-$1.68 \\
79 & 100 & 0.11 & 0.00 & 0.00 & 0.70 & 113.92 & 9.27 & 0.50 & -- & 114.42 & 9.29 & 30421 & 3.49 \\
80 & 101 & 0.00 & 0.00 & 0.64 & 0.76 & 766.24 & 3.29 & 0.25 & -- & 766.49 & 3.29 & 28656 & $-$0.26 \\
81 & 102 & 0.00 & 0.00 & 0.00 & 0.88 & 336.17 & 2.87 & 0.24 & -- & 336.41 & 2.87 & 28400 & $-$0.95 \\
82 & 103 & 0.00 & 0.00 & 0.00 & 0.87 & 332.86 & $-$0.50 & 74.65 & 1.27 & 407.51 & $-$0.18 & 30154 & $-$2.01 \\
83 & 104 & 0.01 & 0.00 & 0.00 & 0.76 & 174.59 & 1.22 & 9.57 & 2.73 & 184.16 & 1.30 & 30766 & 1.87 \\
84 & 105 & 0.25 & 0.00 & 0.86 & 0.78 & 181.64 & 3.34 & 10.65 & $-$0.14 & 192.28 & 3.14 & 30744 & 0.83 \\
85 & 106 & 0.22 & 0.00 & 0.00 & 0.82 & 367.84 & 0.96 & 12.17 & 2.57 & 380.01 & 1.01 & 31676 & 1.05 \\
86 & 107 & 0.04 & 0.00 & 0.07 & 0.77 & 385.95 & $-$0.04 & 69.48 & 1.16 & 455.43 & 0.14 & 36441 & 0.89 \\
87 & 108 & 0.00 & 0.00 & 0.00 & 0.80 & 210.38 & 0.97 & 15.08 & 2.22 & 225.46 & 1.06 & 33215 & $-$2.68 \\
88 & 109 & 0.04 & 0.19 & 0.00 & 0.74 & 257.43 & 1.32 & 13.74 & 2.71 & 271.16 & 1.39 & 37380 & 0.00 \\
89 & 110 & 0.02 & 0.00 & 0.00 & 0.82 & 222.10 & $-$0.52 & 71.80 & $-$0.21 & 293.90 & $-$0.44 & 30104 & $-$0.70 \\
90 & 111 & 0.06 & 0.00 & 0.51 & 0.72 & 420.96 & 10.36 & 0.36 & -- & 421.32 & 10.36 & 35334 & 2.40 \\
91 & 112 & 0.14 & 0.00 & 0.31 & 0.81 & 1114.41 & 2.05 & 10.98 & 5.26 & 1125.40 & 2.08 & 33536 & 0.86 \\
92 & 113 & 0.59 & 0.00 & 0.00 & 0.77 & 131.76 & 4.61 & 18.45 & 1.76 & 150.22 & 4.25 & 32483 & 0.04 \\
93 & 114 & 0.02 & 0.00 & 0.10 & 0.78 & 223.32 & 1.93 & 9.18 & 4.40 & 232.49 & 2.03 & 35604 & 0.42 \\
94 & 115 & 0.00 & 0.00 & 0.83 & 0.67 & 118.25 & $-$0.11 & 75.44 & $-$0.20 & 193.69 & $-$0.14 & 37010 & 0.97 \\
95 & 116 & 0.31 & 0.00 & 0.00 & 0.79 & 212.95 & $-$1.26 & 113.20 & 1.12 & 326.15 & $-$0.45 & 34551 & $-$2.25 \\
96 & 117 & 0.06 & 0.00 & 3.28 & 0.77 & 1144.38 & 4.03 & 0.55 & -- & 1144.93 & 4.03 & 37189 & 0.24 \\
97 & 118 & 0.00 & 0.91 & 1.19 & 0.87 & 467.76 & $-$0.47 & 83.69 & 2.80 & 551.45 & 0.01 & 36697 & $-$1.83 \\
98 & 119 & 0.43 & 0.00 & 0.16 & 0.86 & 302.34 & 2.73 & 13.99 & 3.18 & 316.33 & 2.75 & 36019 & $-$0.13 \\
99 & 120 & 0.07 & 0.00 & 0.00 & 0.83 & 1260.69 & 0.38 & 101.76 & 0.62 & 1362.45 & 0.40 & 34848 & 0.38 \\
\midrule
Mean & -- & 0.05 & 0.19 & 0.18 & 0.75 & -- & 0.63 & -- & 0.87 & -- & 0.81 & -- & 0.08 \\
\end{longtable}
}

\section{Implementation Details}\label{app_B:general}

\subsection{Expanded Background on Flow Matching \& Pedagogical References} \label{app_B:background_flow_matching}

In this section, we expand upon the theoretical foundations established in the introductory Section~\ref{sec:background_FM}. We also include the underlying mechanics of Classifier-Free Guidance and AutoGuidance, providing the necessary context for the extended experiments in the Appendices~\ref{app_A:CFG} and~\ref{app_A:AutoGuidance}. For more comprehensive pedagogical resources, we direct the reader to the excellent course materials from MIT~\cite{flowsanddiffusions2026} and Stanford~\cite{diffStanfordCourse}.

Building on the ODE formulation in Section~\ref{sec:background_FM} (Equation~\ref{eq:ode}), we can view the vector field $u_t$ through the lens of fluid dynamics: $u_t$ describes the instantaneous Eulerian velocity of a fluid at position $x$ and time $t$, while the flow map $\psi_t(x_0)$ traces the Lagrangian trajectory of a massless particle dropped into the fluid at $x_0$, and it is a solution of the ODE:

\begin{equation*}
\begin{gathered}
\psi: [0,1] \times \mathbb{R}^d \rightarrow \mathbb{R}^d, \quad\left(t, x_0\right) \mapsto \psi_t\left(x_0\right) \\
\begin{cases}
\frac{d}{dt} \psi_t\left(x_0\right)=u_t\left(\psi_t\left(x_0\right)\right) \\
\psi_0\left(x_0\right)=x_0
\end{cases}
\end{gathered}
\end{equation*}

Given that $\psi_t(x)$ for each time $t\in [0,1]$ is a $C^r\left(\mathbb{R}^d\right)$ diffeomorphism, a flow model defines a probability path through the push-forward operation:
$$
p_t(x)=p_{init}\left(\psi_t^{-1}(x)\right)\left|\operatorname{det} \partial_x \psi_t^{-1}(x)\right|.
$$
We say that $u_t$ generates $p_t$ if $X_t=\psi_t\left(X_0\right) \sim p_t$ for all $t \in[0,1)$.

Flow Matching is a training recipe to find the appropriate parameters so that the vector field defined by the neural network behaves as intended. To simplify the design of a probability path, flow matching's algorithm defines a conditional probability path $p_t(x|z)$ that interpolates between $p_{init}$ and a Dirac delta at a single data point $z\in \mathbb{R}^d$. 
$$
p_0(\cdot \mid z)=p_{\text {init}}, \quad p_1(\cdot \mid z)=\delta_z \quad \text{for all }z \in \mathbb{R}^d.
$$
From a conditional probability path, we can always define a marginal probability path, which is the mixture over the entire dataset:
\begin{equation*}
    p_t(x) = \int p_t(x|z) p_{data}(z) dz.
\end{equation*}
The corresponding marginal vector field, defined as
\begin{equation*} 
    u_t^{target}(x) = \int u_t^{target}(x|z) \frac{p_t(x|z)p_{data}(z)}{p_t(x)} dz,
\end{equation*}
follows this marginal probability path. This is known as the marginalization trick \cite{lipman2024flowmatchingguidecode}.

To learn $u_t^{target}(x)$, it is enough to minimize the mean-squared error with respect to the conditional vector field, which can be easily computed. This yields the conditional flow matching loss:
\begin{equation*}
    \mathcal{L}_{CFM}(\theta) = \mathbb{E}_{\substack{t \sim \text{Unif} \\ x_0 \sim p_{init}, z \sim p_{data} \\ x \sim p_t(\cdot|z)}} \left[ \| u_t^\theta(x) - u_t^{target}(x|z) \|^2 \right].
 \end{equation*}
Remarkably, minimizing this simple, simulation-free regression objective is equivalent to regressing against the intractable marginal vector field \cite{lipman2024flowmatchingguidecode}. A natural approach to designing a conditional vector field is to minimize the kinetic energy of the flow, inspired by the dynamic Optimal Transport (OT) problem with a quadratic cost. This results in straight sample trajectories at constant velocity:

\begin{equation*}
    u_t^{target}(\,x\mid z)=\tfrac{d}{dt}\psi_t(x_0\mid z)=z-x_0.
\end{equation*}

To guide the generation process based on an input condition $c$, the most straightforward approach is to feed $c$ as an input into the neural network $u_t^{\theta}(x|c)$ (vanilla guidance), but the state-of-the-art approach in image generation is Classifier-Free Guidance (CFG) \cite{ho2021classifierfree}, which defines the following vector field:
\begin{equation} \label{eq:cfg_velocity}
\tilde{u}_t(x|c)=(1 + w) u_t^{\theta}(x|c) - w u_t^{\theta}(x|\emptyset),
\end{equation}
where $u_t^{\theta}(x|\emptyset)$ is learned by the same network by randomly dropping the condition $c$ during training (replacing it with a dedicated null token $\emptyset$) with a certain probability (e.g., 10\%). It is important to highlight that for $w>0$, $\tilde{u}_t$ is not aligned with $u_t^{target}$, so we lose the guarantee that the flow will converge to the true data distribution $p_{data}$. However, empirically, this yields better results in domains like image generation, especially in terms of image alignment with the user prompt (fidelity).

Another common technique in the literature is AutoGuidance \cite{karras2024guidingdiffusionmodelbad}, where the generative model is guided using a less capable version of itself, e.g. an undertrained or smaller-capacity checkpoint, reusing the same vector field formulation as in Equation \ref{eq:cfg_velocity}, defined as: 
\begin{equation} \label{eq:ag_velocity}
\tilde{u}_t(x|c)=(1 + w) u_t^{full}(x|c) - w u_t^{weaker}(x|c),
\end{equation}
where $u_t^{weaker}(x|c)$ is the low-capacity model conditioned on the same set of constraints $c$. The motivation behind this method is twofold: it enables guidance even for unconditional models, and it removes the need to define a null/dedicated conditioning token, as required by CFG. 

\subsection{Architecture Details \& Block Features} \label{app_B:architecture_details}

\begin{figure}[htbp]
    \centering
    \includegraphics[height=0.98\textheight]{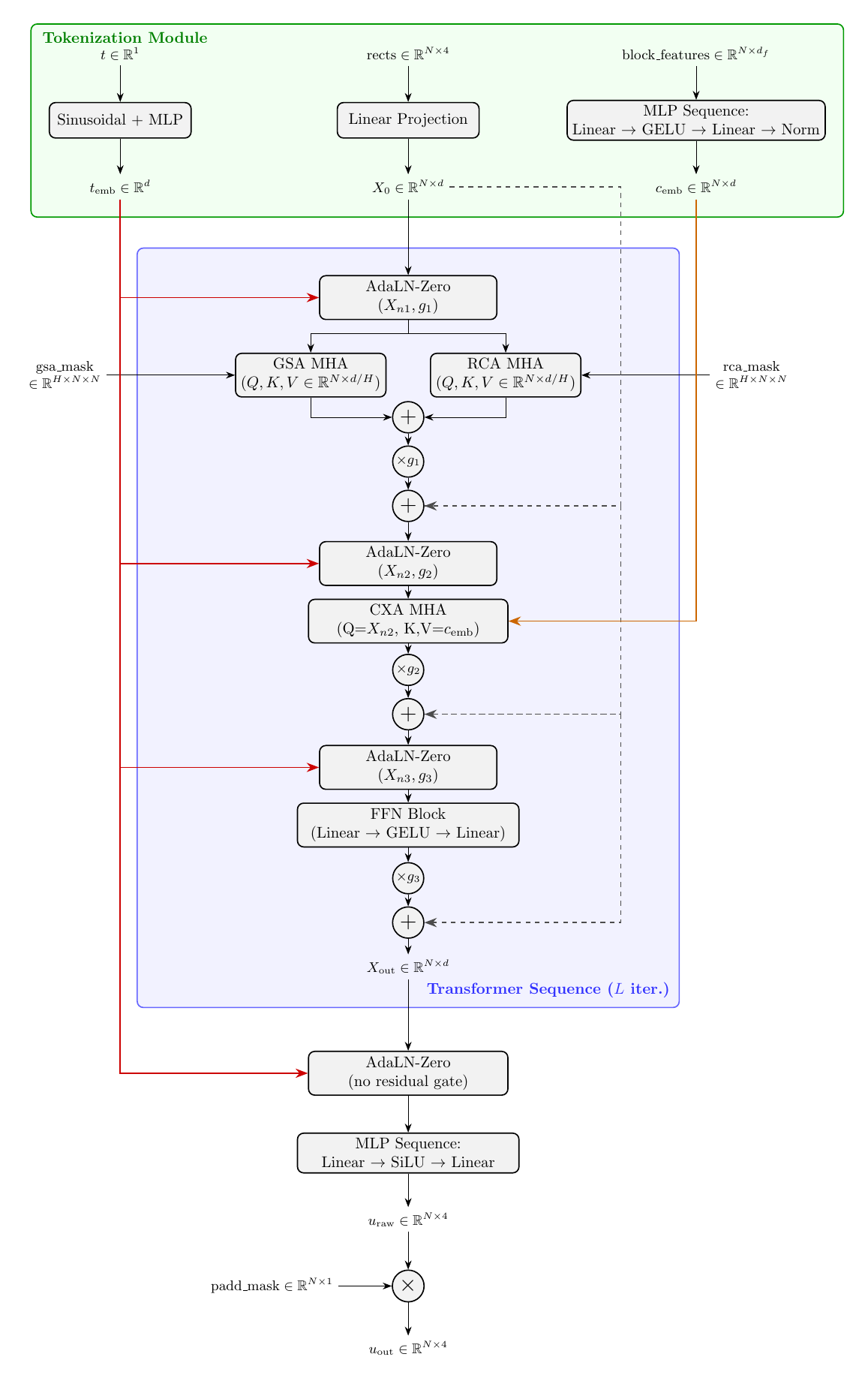}
    \caption{Overview of the architecture. The whole diagram computes one evaluation of a parameterized vector field $u_t^\theta(x, c)$.}
    \label{fig:model_architecture}
\end{figure}

Figure~\ref{fig:model_architecture} illustrates the complete architecture of the neural network. We summarize the main design choices below; the full implementation is available in the public repository\footnote{\url{https://github.com/HPAI-CS-BSC/FlowFloor}, module \texttt{lite\_floorplanning/models}.}.

\paragraph{Tokens.}Each block is represented by one token whose state is $x_i=(c_x, c_y, w, h)$, normalized by the die width and height. Layouts are padded to $N_{\max}=120$ tokens, and a padding mask excludes empty slots from every attention operation and from the output. Since we do not use positional embeddings, the neural network (based on the Transformer architecture) is permutation-equivariant.

\paragraph{Embeddings.} Three inputs are embedded into a common width $d=640$:
(i) the geometry $x_t$, through a linear projection;
(ii) the time $t\in[0,1]$, through a sinusoidal embedding;
(iii) the block features $c\in\mathbb{R}^{N\times d_f}$ (explained below), through an encoder.

\paragraph{Transformer blocks.} The geometry tokens pass through $L=8$ blocks, each made of three residual sub-layers. Each sub-layer is preceded by an AdaLN-Zero modulation driven by the time embedding. The three sub-layers are:
\begin{enumerate}
    \item \emph{Self-attention}: the sum of two parallel multi-head attentions inspired by HouseDiffusion~\cite{HouseDiffusion}: Global Self-Attention (GSA) (each block attends to all blocks), and Relational Cross-Attention (RCA) restricted to the connectivity graph (each block attends only to itself and its b2b neighbours).
    \item \emph{Cross-attention}: the geometry tokens are the queries and the conditioning tokens are the keys and values.
    \item \emph{Feed-forward network}: $d\to 4d\to d$ with GELU.
\end{enumerate}
All attention layers use 10 heads of dimension 64.

\paragraph{Output head and hard constraints.} A final time-modulated LayerNorm (shift and scale only, zero-initialized) is followed by a two-layer MLP that maps each token to its 4-dimensional velocity. This velocity is multiplied by the padding mask and by a per-coordinate constraint mask. The constraint mask zeroes $(w,h)$ for fixed-shape blocks and all four coordinates for preplaced blocks, so these coordinates never change during integration and the fixed and preplaced constraints hold by construction.

\paragraph{Block features.} The following per-block features are packed into a vector with 27 entries ($d_f=27$ in the diagram):

\begin{itemize}
    \item \textbf{Block-to-block edges} (4 entries; block adjacency in the connectivity graph):
    \begin{itemize}
        \item Sum of edge weights incident to the block (weighted degree).
        \item Number of incident edges (degree).
        \item Maximum incident edge weight.
        \item Mean incident edge weight.
    \end{itemize}

    \item \textbf{Pin-to-block edges} (6 entries; edges to pins/external ports):
    \begin{itemize}
        \item Sum of incident pin edge weights (weighted pin degree).
        \item Number of incident pin edges (pin degree).
        \item Maximum incident pin edge weight.
        \item Mean incident pin edge weight.
        \item Weighted-mean horizontal position of its incident pins.
        \item Weighted-mean vertical position of its incident pins.
    \end{itemize}

    \item \textbf{Size} (1 entry):
    \begin{itemize}
        \item Area budget of the block (lower bound of its area), normalized by the die area.
    \end{itemize}

    \item \textbf{Placement rules} (16 entries):
    \begin{itemize}
        \item Fixed/preplaced status, encoded jointly in two binary entries: $[0,0]$ free, $[1,0]$ fixed shape, $[1,1]$ preplaced (fixed shape and location).
        \item MIB group it belongs to (one-hot over \{none, 1, \dots, 4\}).
        \item Cluster group it belongs to (one-hot over \{none, 1, \dots, 4\}).
        \item Boundary constraint, as four binary flags (left, right, top, bottom); a corner constraint sets two flags.
    \end{itemize}
\end{itemize}

All edge weights, both b2b and p2b, are divided by a single per-layout divisor: the median of all edge weights in that layout. This removes the absolute weight scale while preserving the relative importance of b2b and p2b connections. Pin positions are normalized by the die dimensions, so the pin centroids lie in $[0,1]^2$. During training, with probability $0.1$ per layout, the 16 placement-rule entries are zeroed, and the constraint mask is lifted, so the model also learns to place layouts without placement rules. This differs from CFG dropout, which erases all block feature information.

\subsection{Initial Distribution Design} \label{app_B:initial_dist_design}

The blocks are placed initially using the following procedure. The order in which the steps are presented dictates the priority in case of conflicting instructions:

\begin{enumerate}
    \item Blocks with fix ($w,h$ given) and preplaced ($c_x,c_y,w,h$ given) constraints have their corresponding values hard-coded in the solution from the start.
    \item The area of each block gets determined by its area budget. Even though the area budget is just a lower bound, it is a good heuristic to enforce it since the total area of the chip is a minimization objective. The final shape will be determined by the aspect ratio, which is randomly initialized from a log-uniform distribution to ensure that the probabilities of wide and tall blocks are balanced.
    \item Only one aspect ratio is sampled for each MIB group since they should all share the same area and shape.
    \item For blocks with p2b connections, their center is placed at the pin centroid to minimize p2b connectivity, and pushed within the die limits if needed. We observed a huge positive impact on the final p2b connectivity with this technique.
    \item Blocks with boundary constraints are placed uniformly along the target boundary.
    \item The remaining centers (free blocks) are sampled from the mean of three independent and identically distributed $\mathcal{U}(0,1)$. We do this because both p2b and boundary conditions place blocks on the boundaries of the die, which leaves a significant amount of free space in the center (see an example in Figure~\ref{fig:4_1_1_samp_12_quiver}). Averaging $k$ uniforms exploits that by concentrating free blocks' mass towards the die center, like a Gaussian, without compromising the boundary limits.
    \item The clustering condition is the most challenging to encode. First, we take the mean position of blocks with preplaced, p2b, or boundary conditions from the group as the anchor point. Clusters with no such blocks use the mean of all blocks as the anchor. Finally, we gently push all free blocks in the group towards the anchor point. The strength of the push is set halfway between the random centers from step 6 and the anchor point $\pm$ jitter $\sim\mathcal{U}(-0.03,0.03)$.
    \item Finally, all centers are clamped according to their size to ensure everything fits inside the unit die without compromising the area budget. 
\end{enumerate}

\subsection{Constraint Violation Measurements}\label{app_B:metric_def}

We designed the following continuous metrics to measure our results in both hard (overlap and area budgets) and soft (MIB, cluster and boundary) constraints:

\begin{itemize}
    \item \textbf{Overlap:} $\texttt{overlap\_mean\%}=p$ means that the excess overlapping area, $\sum \text{area}(R_i) - \text{area}(\bigcup R_i)$, equals $p\%$ of the total die area (rather than the chip's bounding box). It is $0$ iff no two blocks overlap.
    \item \textbf{Area budgets:} $\texttt{area\_budget\_shortfall\%}=p$ means blocks fall, on average, $p\%$ of their target area short. Over-budget blocks contribute 0, so larger-than-target blocks cannot cancel a deficit elsewhere. The metric is $0$ iff every block meets its budget.
    \item \textbf{Multi-Instantiated Block (MIB):} $\texttt{mib\_mean\%} = p$ means that the side lengths within a group vary by $p\%$ relative to that group's average size. This is the average of the relative variations (the standard deviation divided by the mean) for both sides of the rectangle:
    $$
    \frac{1}{2}\left(\frac{\sigma_1}{\mu_1}+\frac{\sigma_2}{\mu_2}\right),
    $$
    where the subscripts 1 and 2 represent the measurements for the short and long sides of the rectangle, respectively. This value is $0$ iff all members of every group have the same dimensions. Normalizing by the group mean (rather than the die) makes it independent of the block's size.
    \item \textbf{Cluster:} $\texttt{cluster\_mean\%}=p$ means that, on average across cluster groups, one must move blocks a total distance of $p\%$ of the die diagonal to make each cluster connected. It is $0$ iff every group is already connected (its pieces overlap or touch). The computation uses the minimum spanning tree of the complete graph weighted by pairwise distances.
    \item \textbf{Boundary:} $\texttt{boundary\_mean\%}=p$ means the boundary-constrained blocks sit, on average, $p\%$ of the die's width/height away from their target edge. It is normalized by the total die size rather than the chip's bounding box. It is $0$ iff every constrained block touches all its required edges.
\end{itemize}

Fixed and preplaced constraints are satisfied by construction for our model, so no need to define continuous counterparts.

\subsection{Code and Data Supplement}

All training, inference, and analysis code is publicly available on GitHub\footnote{\url{https://github.com/HPAI-CS-BSC/FlowFloor}} under the Apache-2.0 license. The \texttt{README.md} gives an overview of the repository, and \texttt{tutorial\_inference.md} is a step-by-step guide to running inference (configuration, outputs, metrics, guidance and ensembles). All hyperparameters are set in YAML configuration files: one for each of the three training phases, and \texttt{FlowFloor\_inference\_all.yml}, which reproduces the reported results (best of 200 candidates on all 100 FloorSet-Lite test circuits). The repository also includes the scripts for the trajectory-straightness and diversity analyses.

The three trained checkpoints, one per training phase, are available on Hugging Face\footnote{\url{https://huggingface.co/HPAI-CS-BSC/FlowFloor}}; they can also be retrained with the provided code. All metrics are computed with FloorSet's own cost function: FloorSet~\cite{mallappa2024floorsetvlsifloorplanning} is included as a Git submodule pinned to a fixed commit. The FloorSet-Lite data, distributed by Intel Labs, must be downloaded separately: inference only needs the 100-circuit test partition, while training also needs the 1M-layout training partition. The \texttt{README.md} gives the download commands for both.

\end{document}